\documentclass[11pt]{article}

\usepackage[T1]{fontenc}
\usepackage[top=2.5cm,bottom=2.5cm,left=2.5cm,right=2.5cm,headheight=30pt,headsep=20pt]{geometry}
\usepackage{times}
\usepackage{microtype}

\usepackage{fancyhdr}
\usepackage{ragged2e}
\usepackage{placeins}
\usepackage{parskip}
\usepackage{float}
\usepackage{graphicx}
\usepackage{xspace}
\usepackage{setspace}
\usepackage[table]{xcolor}

\usepackage[skins]{tcolorbox}

\usepackage[indentafter]{titlesec}
\usepackage[format=plain,labelformat=simple,labelsep=period,font=small,compatibility=false]{caption}

\usepackage{amsmath,amssymb}
\usepackage{booktabs,multirow,array,tabularx,colortbl,makecell}
\usepackage{tikz}
\usetikzlibrary{arrows.meta,positioning,fit,backgrounds,shadows}

\usepackage{enumitem}
\usepackage[numbers,sort&compress]{natbib}
\usepackage[colorlinks=true,citecolor=blue,linkcolor=blue,urlcolor=blue]{hyperref}

\definecolor{linkerfontbg}{HTML}{F5F6FF}   
\definecolor{irisInk}{HTML}{29343F}
\definecolor{irisSlate}{HTML}{5C6B78}
\definecolor{irisBlue}{HTML}{5B7897}
\definecolor{irisBlueBg}{HTML}{EEF3F8}
\definecolor{irisTeal}{HTML}{5F918D}
\definecolor{irisTealBg}{HTML}{EAF3F2}
\definecolor{irisSand}{HTML}{B89168}
\definecolor{irisSandBg}{HTML}{F7F0E7}
\definecolor{irisSage}{HTML}{78967D}
\definecolor{irisSageBg}{HTML}{ECF3EC}
\definecolor{irisLilac}{HTML}{8274A4}
\definecolor{irisLilacBg}{HTML}{F1EFF7}
\definecolor{irisRose}{HTML}{AE7272}
\definecolor{irisRoseBg}{HTML}{F8EEEE}
\definecolor{irisGrayBg}{HTML}{F4F6F8}

\newcommand{\irisRegular}[1]{\sffamily\fontsize{#1}{#1}\selectfont}
\newcommand{\irisBold}[1]{\irisRegular{#1}\bfseries}
\ifdefined\XeTeXversion
  \IfFileExists{figures/fonts/ComicNeue-Regular.ttf}{%
    \renewcommand{\irisRegular}[1]{\fontsize{##1}{##1}\selectfont
      \font\irisFace="[figures/fonts/ComicNeue-Regular.ttf]:mapping=tex-text" at ##1pt\irisFace}%
    \renewcommand{\irisBold}[1]{\fontsize{##1}{##1}\selectfont
      \font\irisFace="[figures/fonts/ComicNeue-Bold.ttf]:mapping=tex-text" at ##1pt\irisFace}%
  }{}
\fi
\definecolor{irisNavy}{HTML}{0D314A}
\definecolor{irisSea}{HTML}{96582F}
\definecolor{irisSteel}{HTML}{416947}
\definecolor{irisRule}{HTML}{95ADBD}
\definecolor{irisApricot}{HTML}{F6E2D2}
\definecolor{irisCopper}{HTML}{CD966B}
\definecolor{irisLeaf}{HTML}{E0ECDB}
\definecolor{irisFern}{HTML}{8BAF84}
\definecolor{irisWire}{HTML}{506C81}
\tikzset{
  iris diagram/.style={
    font=\irisRegular{9},
    text=irisNavy,inner sep=0pt,outer sep=0pt,
    line cap=round,line join=round
  },
  iris title/.style={anchor=west,font=\irisBold{11.5}},
  iris label/.style={anchor=west,font=\irisBold{10}},
  iris arrow/.style={-{Stealth[length=1.55mm,width=1.28mm]},
    draw=irisWire,line width=.68pt,rounded corners=1.8pt},
  iris card/.style={align=center,draw=irisRule,fill=white,rounded corners=3pt,
    line width=.62pt,minimum height=.65cm},
  iris block/.style={iris card,minimum width=3.68cm,minimum height=1.58cm},
  iris note/.style={font=\irisRegular{8.6},fill=white,inner xsep=4pt},
  iris bar/.style={fill=irisBlueBg,draw=irisRule,line width=.65pt,rounded corners=4pt}
}

\newcommand{\irisPanel}[6]{%
  \begin{scope}
    \clip[rounded corners=5pt] (#1,-3.64) rectangle (#2,-10.02);
    \fill[#3!17] (#1,-3.64) rectangle (#2,-10.02);
    \fill[#3] (#1,-3.64) rectangle (#2,-4.34);
  \end{scope}
  \draw[#4,line width=.72pt,rounded corners=5pt] (#1,-3.64) rectangle (#2,-10.02);
  \node[iris title] at (#1+.21,-4) {#5\quad #6};%
}

\titleformat{\section}{\Large\sffamily\bfseries\raggedright}{\thesection}{1em}{}
\titleformat{\subsection}{\large\sffamily\bfseries\raggedright}{\thesubsection}{1em}{}
\titleformat{\subsubsection}{\normalsize\sffamily\bfseries\raggedright}{\thesubsubsection}{1em}{}

\DeclareCaptionLabelSeparator{custom}{. }
\newcommand{\methodname}{Linker-DREAM}
\newcommand{\method}{\methodname\xspace}

\newcommand{\metadatalist}{}
\newcommand{\metadataformat}[2][]{{\small {\sffamily\bfseries #1:} #2}}
\newcommand{\metadata}[2][]{\expandafter\def\expandafter\metadatalist\expandafter{\metadatalist\metadataformat[#1]{#2}\par}}

\def\title#1{\def\titlelist{{\huge\sffamily\bfseries #1}}}
\def\abstract#1{\def\abstractlist{{\normalsize #1}}}

\makeatletter
\newcommand{\mymaketitle}{%
  \begin{tikzpicture}[remember picture,overlay]
    \node[anchor=north east,inner sep=0pt]
      at ([xshift=-2.45cm,yshift=-1.35cm]current page.north east)
      {\includegraphics[width=3.25cm]{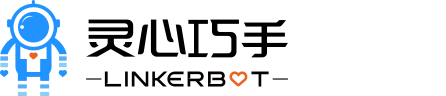}};
  \end{tikzpicture}%
  \setlength{\parindent}{0cm}%
  \centering
  {\setstretch{1.2}\titlelist\par}%
  \vspace{8pt}%
  \begin{tcolorbox}[enhanced,frame hidden,colback=white,arc=10pt,left=0.5cm,right=0.5cm,top=0.5cm,bottom=0.5cm]%
    \setlength{\parindent}{0cm}\setlength{\parskip}{0cm}%
    \raggedright
    \@author
  \end{tcolorbox}%
  \vspace{8pt}%
  \begin{tcolorbox}[enhanced,frame hidden,colback=linkerfontbg,arc=10pt,left=0.5cm,right=0.5cm,top=0.5cm,bottom=0.5cm]%
    \setlength{\parindent}{0cm}\setlength{\parskip}{0.5cm}%
    \abstractlist\par
    \vspace{15pt}%
    {\setlength{\parskip}{0cm}\metadatalist\par}%
  \end{tcolorbox}%
  \vspace{8pt}%
}
\def\maketitle{\mymaketitle}
\makeatother

\title{Linker-DREAM:Drafted Reference keyframes for Embodied Action Mapping}

\author{
\begin{center}
    Tongyu Wei$^{\ddagger\dagger}$ \quad
    Siyuan Zhang$^{\ddagger}$ \quad
    Xuetao Xing$^{*}$ \quad
    Huaxia Xia
    \\[12pt]
    $^{\ddagger}$\,Co-first authors \quad $^{\dagger}$\,Project Lead \quad $^{*}$\,Corresponding Author (\href{mailto:xuetao@linkerbot.cn}{\textcolor{irisWire}{xuetao@linkerbot.cn}})
\end{center}
}

\begin{document}

\abstract{
\spaceskip=.23em plus .12em minus .085em\relax
Dexterous manipulation demands semantic understanding, geometric planning, and fast contact control at once. The emerging System2--System1--System0 stack meets these demands by layering a slow System2 VLM, a fast System0 contact loop, and a learned System1 visuomotor policy---a VLA or world-action model (WAM)---that supplies the trajectory in between. Training System1 can require substantial robot interaction data, and generalization to unfamiliar dexterous contact configurations remains challenging. However, removing System1 would place this burden directly on the foundation model: the high-dimensional gesture space of a dexterous hand remains challenging to control reliably by mapping language and pixels directly to finger motion. We introduce Linker-DREAM, a two-layer architecture configurable across robot embodiments. It supports dexterous hands and parallel-jaw grippers with either RGB-D or multi-view RGB cameras. It removes System1 and separates planning from contact control through an explicit action interface. The core of System2, the Robot Usage Agent, is \emph{task-keyframe generation}. It turns high-DoF hand control into an object-conditioned visual intermediate: a planning model proposes alternative contact strategies, an image-generation model produces anthropomorphic task keyframes that encode the hand posture and its functional contact locus, and a selector ranks them for physical search. Keyframes show where a hand ($H$) meets an object ($O$) in $H{\rightarrow}O$. For a hand holding an object ($HO$), they also show the object's contact with a target or support ($HO{\rightarrow}O$). These keyframes let the foundation model reason at the granularity of gesture and contact locus rather than directly regressing finger joints. System2 also reconstructs a calibrated 3D scene, searches for physically valid contact states under kinematics, reachability, collision, and contact stability, and maps the selected keyframe to embodiment-specific arm--hand action chunks. Generated images supply only gesture and contact priors. Calibrated observations anchor scene geometry, and hidden surfaces are estimated. No task-specific System1 policy is trained. Across 40 episodes on four selected RoboDojo tasks, \method achieved a mean process score of 90.5. With the System0 contact controller disabled, the robot succeeded in 56 of 70 real-world trials (80.0\%). In a representative real-robot task, \method reduces estimated token costs relative to Astra Direct Control by 85--87.5\% on the first run and 92.5--95\% with scene reuse. Planning time falls from 60\,min to about 6\,min including initial modeling and to 3\,min when the robot reuses calibrated scene geometry.
}

\maketitle
\justifying

\section{Introduction}
\label{sec:intro}

Dexterous manipulation with multi-fingered hands is among the most remarkable human abilities, and giving robots the same ability is a central goal of physical intelligence. The difficulty is not only \emph{where} to place the fingers. A dexterous hand has a high-dimensional space of finger, thumb, wrist, and contact configurations; among them, a robot must choose \emph{which gesture} to form, \emph{how to reach} it over a sequence of stages, and \emph{how to react} when contact occurs. These demands operate at different levels: gesture selection is semantic, motion planning is geometric, and contact control is fast and physical.

The field is converging on a layered answer, the System2--System1--System0 stack~\cite{gr00t, helix02}: a slow System2 VLM reasons, a fast System0 reflex layer reacts, and in between a learned System1 visuomotor policy---a vision-language-action (VLA) or world-action model (WAM)~\cite{openvla, pi0, gemini}---supplies the trajectory. This stack addresses the control-rate gap, but it moves the dexterous hand's combinatorial gesture space into System1: some policies transfer to unfamiliar objects and instructions~\cite{rt2}, but collecting demonstrations that cover diverse finger postures and contact configurations can be expensive.

Recent frontier foundation models have blurred this division. Gemini Robotics~\cite{gemini} reasons over language and vision to command a robot arm directly, and GPT-6 Astra~\cite{astra} has been shown to act as a robot policy across manipulation benchmarks. This raises a natural question: if a foundation model can drive manipulation, is a separately trained System1 policy still necessary? Simply removing System1, however, moves the problem rather than eliminating it. A foundation model still has to translate language and pixels into a physically meaningful gesture in a high-DoF hand space; asking it to regress finger joints or enumerate every contact pattern directly is neither reliable nor reusable.

We address both problems with \method. Its System2 planner uses \emph{task-keyframe generation} across robot embodiments. Imagined visual references clarify which contacts the task requires, and measured geometry determines whether the robot can make those contacts. A task keyframe serves as an object-conditioned visual intermediate between the foundation model and the physical hand. A planning model proposes alternative contact strategies; an image-generation model renders anthropomorphic keyframes that bind a hand posture to a functional contact locus; and a selector ranks them for physical search. For $H{\rightarrow}O$, the keyframe specifies how the hand contacts the object. For $HO{\rightarrow}O$, it additionally specifies where the held object contacts or is released against a second object or support. The keyframe therefore reduces high-dimensional finger control to a compact decision about gesture and task-relevant contact location. The physical stage then reconstructs a calibrated 3D scene from observations, searches valid contact and motion candidates under kinematic, reachability, collision, and contact constraints, and maps the selected keyframe to an embodiment-specific arm--hand action chunk. This formulation applies to both $H{\rightarrow}O$ and $HO{\rightarrow}O$ interactions.

The same controller logic is parameterized by a declarative robot embodiment, including dexterous hand or parallel-jaw gripper, single- or dual-arm kinematics, and RGB-D or multi-view RGB camera configurations. \method requires no task-specific System1 policy training. In this report we document and validate the System2 side.

To summarize, our contributions are as follows.
\begin{itemize}[leftmargin=*]
\item \textbf{Imagined Contact References.} We generate object-conditioned task keyframes so a foundation model can compare alternative hand postures and functional contact regions.
\item \textbf{Geometry-Grounded Physical Search.} The selected keyframe guides contact search on measured geometry for $H{\rightarrow}O$ and $HO{\rightarrow}O$ tasks, with kinematic, collision, contact, and task-specific stability checks.
\item \textbf{A Configurable Agent Harness for Multiple Robot Embodiments.} Our harness shares planning logic across dexterous hands and parallel-jaw grippers, single or dual arms, and RGB-D or multi-view RGB cameras.
\end{itemize}

\section{Related Work}
\label{sec:related}

We review learned visuomotor policies and their ability to transfer across tasks, direct visual control and robot-use agents, and the methods for contact generation, scene reconstruction, and physical planning that inform \method.

A learned System1 policy maps observations to robot actions~\cite{gr00t, helix02}. Diffusion Policy~\cite{diffusion} denoises an action trajectory, while ACT~\cite{act} predicts chunks of low-level actions. Generalist policies can draw on experience across tasks and embodiments~\cite{openvla, pi0, octo, gemini}. For example, RT-2~\cite{rt2} demonstrates transfer to novel objects and commands absent from its robot training data. Octo~\cite{octo} can control several robots directly in familiar environments and adapt to new settings with limited target-domain data.

For high-DoF hands, collecting robot demonstrations that cover many combinations of hand posture, contact location, and object geometry can be costly. Dexterous Point Policy~\cite{dexpointpolicy} reduces this burden by learning from human videos. Tactile representations such as LingBot-Touch~\cite{lingbot} provide additional information during contact. Our work focuses on a complementary planning question. Given a proposed gesture for a new object, can the robot reach the intended contacts and maintain clearance throughout the approach?

Foundation models also support two approaches to robot control that are relevant here. A model can issue actions directly in a visual feedback loop or coordinate tools and programs as a robot-use agent~\cite{isola}.

Classical visual servoing closes a perception--action loop in image space, with image-based and position-based variants distinguished by the error signal they regulate~\cite{visualservo}. Its modern form lets a foundation model serve directly as the policy---observe the current frame, judge the hand--object relation, move, then re-observe. Gemini Robotics~\cite{gemini} commands a robot arm from language and vision, and GPT-6 Astra~\cite{astra} acts as a robot policy across manipulation benchmarks. A real-time analogue of this direct visual-action loop is Skydive~\cite{skydive}, a streaming computer-use agent that continuously observes a live screen and acts through interface controls; the same observation--action pattern can be mapped to robot views and actuator controls. In our real-robot trials, this direct route has difficulty avoiding self-collision with the robot body and still performs poorly on high-DoF dexterous-hand gestures. More generally, the direct-control loop is intuitive and general, but it reasons in pixels rather than reusable geometry, is expensive in tokens, and leaves no reusable skill---the exploration cannot be replayed.

The second, more active alternative wraps the model in a harness of tools and programs instead of driving the robot directly. Its earlier form keeps the language model as a source of high-level intent, leaving execution and checking to a constrained, hand-built tool layer---status reads, pixel-to-position queries, SDK backends, IK, and planning---that stores experience as reusable skills~\cite{cap}. Execution is rigorous and safe, but the model's cognition stops at the tool boundary: hand cognition remains weak---gestures still need human guidance---and skills transfer poorly across objects.

A more recent line, by contrast, makes the model itself the agent. Robot-use agents interact with robots through sensor and actuator APIs, much as computer-use agents interact with software interfaces. They reason about goals, select tools, and write programs to carry out tasks. Architecturally, RobotUse~\cite{robotuse} allocates computation, context, and decisions across a language planner, a visual decision agent, and a geometry backend; ManipISA~\cite{manipisa} couples an LLM planner with a monitored execution layer; and ManiAgent~\cite{maniagent} coordinates dedicated perception, reasoning, and action agents. On the deployment axis, OpenRUA~\cite{openrua} shows these robot-use agents act as zero-shot visuomotor policies over native ROS~2, and Fast-RUA~\cite{fastrua} post-trains an open-weight agent for real-time control; harness studies~\cite{justrua, xharness} show the harness matters as much as the model. These agents nonetheless mostly operate at the language-planning and tool-calling level. \method adopts this robot-use-agent formulation for its own System2, the Robot Usage Agent (RUA) of Sec.~\ref{sec:method}, but pushes it down into task-keyframe and contact-strategy selection, calibrated scene reconstruction, physical contact search, and embodiment-conditioned arm--hand planning. Contact control is left at a System0 boundary.

Recent agentic frameworks reconstruct simulation worlds from real observations and orchestrate policy development with feedback and skill reuse~\cite{r2w2r, agenticr2s}. They share our motivation---replacing a fixed end-to-end pipeline with an agent that plans in a reusable intermediate representation and distills experience---but target simulation-world fidelity and policy learning rather than task-conditioned contact-strategy selection. Having covered how actions are produced, we turn to the specialist mechanisms our architecture relies on---task-keyframe and contact-strategy generation, calibrated scene reconstruction, and physical contact planning.

For gesture and contact-mode generation, dexterous grasping offers the largest body of algorithms. DexGraspNet~\cite{dexgraspnet} synthesizes a large-scale dataset of dexterous grasps in simulation, and GraspNet-1Billion~\cite{graspnet} benchmarks general-object grasping; together they made such grasping tractable. UniDexGrasp~\cite{unidexgrasp} learns a universal dexterous grasp policy over such data, yet this line mostly outputs a single grasp pose or a single policy rather than generating and selecting among multiple candidate gestures. OmniDexGrasp~\cite{omnidex} similarly generates a \emph{single} human grasp image and transfers it to robot actions through hand--object reconstruction and retargeting, with a force-aware adaptive grasp to stabilize contact. It demonstrates strong real-world success but remains single-shot---the gap our multi-strategy contact selection targets, using grasp as its current $H{\rightarrow}O$ instance.

For image-to-3D, diffusion priors lift 2D images into 3D: DreamFusion~\cite{dreamfusion} optimizes a radiance field from text, and Zero-1-to-3~\cite{zero123} reconstructs an object from a single image. These methods target asset generation for rendering rather than for planning. \method separates the two roles: generated task keyframes provide visual contact intent only, while calibrated RGB-D observations or calibrated multi-view RGB observations, camera geometry, and robot URDFs drive a procedural Blender scene reconstruction whose metric geometry is checked and can be reused as an episode asset.

For keypoint planning, recent work treats keypoints as a compact, interpretable representation that ties perception and planning to control: ReKep~\cite{rekep} has a VLM emit relational keypoint constraints that become optimization objectives, KUDA~\cite{kuda} unifies visual prompting and learned dynamics through keypoints, and Dexterous Point Policy~\cite{dexpointpolicy} along with multi-keypoint affordances~\cite{mka} drive dexterous-hand control from wrist-and-fingertip keypoints. \method instead uses visual keyframes and image contact cues only to condition a measured physical contact search; the executable bridge is an embodiment-specific arm--hand action chunk compiled and checked against the reconstructed scene.

\section{Method}
\label{sec:method}

\begin{figure}[t]
  \centering
  \begin{tikzpicture}[iris diagram,font=\irisRegular{8.4}]
    \node[align=center,font=\irisBold{8.8}] at (1.26,-.16) {RGB-D /\\Multi-view RGB};
    \node at (1.26,-1.47) {\includegraphics[width=2.50cm]{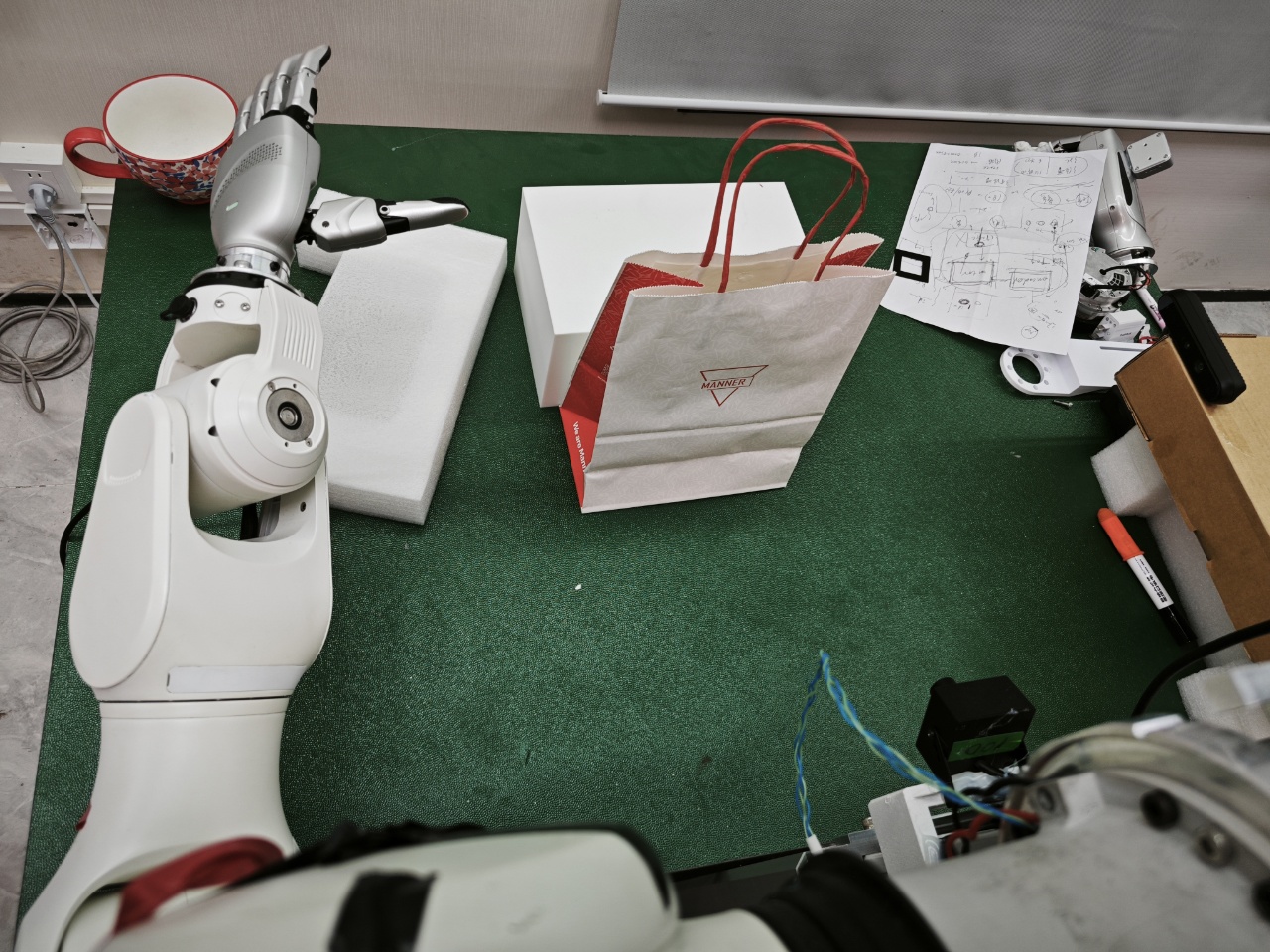}};
    \node[iris card,fill=irisBlueBg,minimum width=2.5cm] at (1.26,-2.87)
      {{\irisBold{8.8}Lift the bag}\\+ robot state};
    \path[iris bar,rounded corners=6pt] (2.94,0) rectangle (13.45,-3.20);
    \node[iris title] at (3.16,-.35) {System2\enspace Robot Usage Agent};
    \node[anchor=east] at (13.2,-.35) {$H{\rightarrow}O$ / $HO{\rightarrow}O$\qquad EmbodimentSpec};
    \node[iris card,minimum width=2.12cm,minimum height=1.99cm] (sop) at (4.23,-1.84) {};
    \node[font=\irisBold{9.4}] at (4.23,-1.14) {SOP planner};
    \foreach \y/\w in {1.49/.81,1.72/1.06,1.95/.66}{
      \fill[irisBlue] (3.62,-\y) circle (.05);
      \draw[irisRule,line width=1.6pt] (3.80,-\y) -- ++(\w,0);
    }
    \node at (4.23,-2.39) {Subtask plan};
    \node[iris card,draw=irisCopper,fill=irisApricot!52,minimum width=3.07cm,
      minimum height=.85cm] (vis) at (7.41,-1.27)
      {{\irisBold{9.3}A\enspace Task keyframes}\\Contact intent};
    \node[iris card,draw=irisFern,fill=irisLeaf!55,minimum width=3.07cm,
      minimum height=.85cm] (geom) at (7.41,-2.41)
      {{\irisBold{9.3}B\enspace 3D reconstruction}\\Metric geometry};
    \node[iris card,minimum width=3.67cm,minimum height=1.99cm] (motion) at (11.40,-1.84) {};
    \node[font=\irisBold{9.6}] at (11.40,-1.15) {Physical search};
    \node at (11.40,-1.58) {Contacts + action chunk};
    \foreach \x/\v in {10.1/{x_1},10.94/{x_2},12.65/{x_T}}{
      \node[iris card,minimum width=.66cm,minimum height=.52cm,fill=irisBlueBg]
        at (\x,-2.27) {$\v$};
    }
    \node at (11.80,-2.27) {$\cdots$};
    \draw[iris arrow] (2.54,-1.84) -- (sop.west);
    \draw[irisWire,line width=.65pt] (2.51,-2.88) -| (2.73,-1.84);
    \fill[irisWire] (2.73,-1.84) circle (.045);
    \draw[irisWire,line width=.68pt] (sop.east) -- (5.58,-1.84);
    \fill[irisWire] (5.58,-1.84) circle (.045);
    \draw[iris arrow] (5.58,-1.84) |- (vis.west);
    \draw[iris arrow] (5.58,-1.84) |- (geom.west);
    \draw[iris arrow,irisSea] (vis.east) -- (9.565,-1.27);
    \draw[iris arrow,irisSteel] (geom.east) -- (9.565,-2.41);
    \node[iris card,minimum width=2.52cm,minimum height=3.18cm,fill=irisGrayBg]
      (ctrl) at (15.12,-1.60) {};
    \node[font=\irisBold{11.5}] at (15.12,-.35) {System0};
    \node[font=\irisRegular{7.5},text=irisSlate] at (15.12,-.729) {Off in robot trials};
    \node at (15.12,-1.55) {\includegraphics[width=1.98cm]{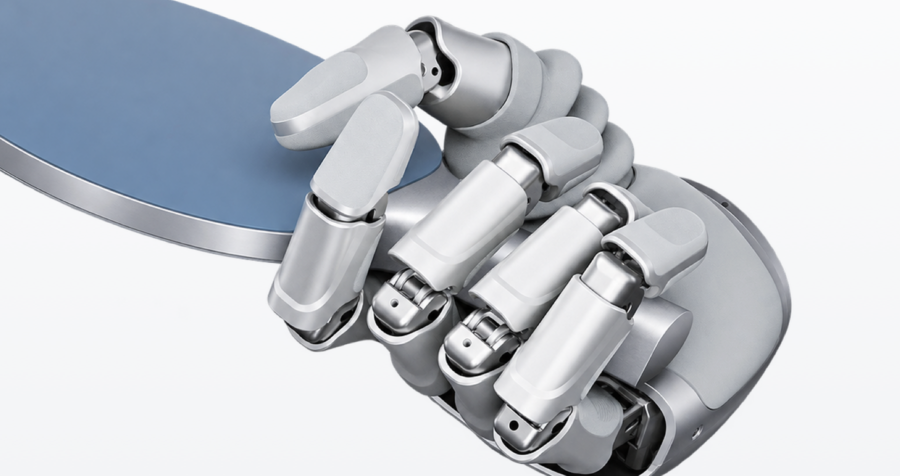}};
    \node[align=center,font=\irisRegular{7.3}] at (15.12,-2.57) {{\irisBold{9}Contact control}\\[1pt]Embodiment-specific\\interface};
    \draw[iris arrow,dashed] (motion.east) -- (13.86,-1.84);

    \irisPanel{0}{7.81}{irisApricot}{irisCopper}{A}{Visual contact selection}
    \irisPanel{8.05}{16.39}{irisLeaf}{irisFern}{B}{Scene reconstruction and physical search}
    \draw[irisCopper,line width=.7pt,dashed] (6.20,-3.20) -- (6.20,-3.64);
    \draw[irisFern,line width=.7pt,dashed] (8.66,-3.20) -- (8.66,-3.64);
    \node[iris label] at (.22,-4.73) {$K$ strategies};
    \node[iris label] at (2.48,-4.73) {Image model};
    \node[iris label] at (4.89,-4.73) {Rank strategies};
    \node[iris card,draw=irisCopper,minimum width=1.51cm,minimum height=1.24cm]
      (plan) at (.96,-5.98) {{\irisBold{9}Planner}\\Roles and\\sites};
    \foreach \y/\i in {5.25/1,6.71/K}{
      \node[iris card,draw=irisCopper,minimum width=.76cm,minimum height=.52cm,
        fill=irisApricot!45] (s\i) at (2.51,-\y) {$s_{\i}$};
      \node[iris card,draw=irisCopper,minimum width=.76cm,minimum height=.52cm]
        (c\i) at (3.81,-\y) {$c_{\i}$};
      \draw[iris arrow,irisSea] (s\i.east) -- (c\i.west);
    }
    \draw[irisSea,line width=.6pt] (plan.east) -- (1.91,-5.98);
    \draw[iris arrow,irisSea] (1.91,-5.98) |- (s1.west);
    \foreach \x in {2.51,3.81}{
      \foreach \dy in {-.10,0,.10}{\fill[irisSea] (\x,{-5.98+\dy}) circle (.022);}
    }
    \draw[iris arrow,irisSea] (1.91,-5.98) |- (sK.west);
    \node[iris card,draw=irisCopper,minimum width=1.20cm,minimum height=1.24cm]
      (vlm) at (5.17,-5.98) {{\irisBold{9}VLM}\\Reject\\and rank};
    \draw[irisSea,line width=.62pt] (c1.east) -| (4.38,-6.71) -- (cK.east);
    \draw[iris arrow,irisSea] (4.38,-5.98) -- (vlm.west);
    \node (picked) at (6.85,-5.98) {\includegraphics[width=1.50cm]{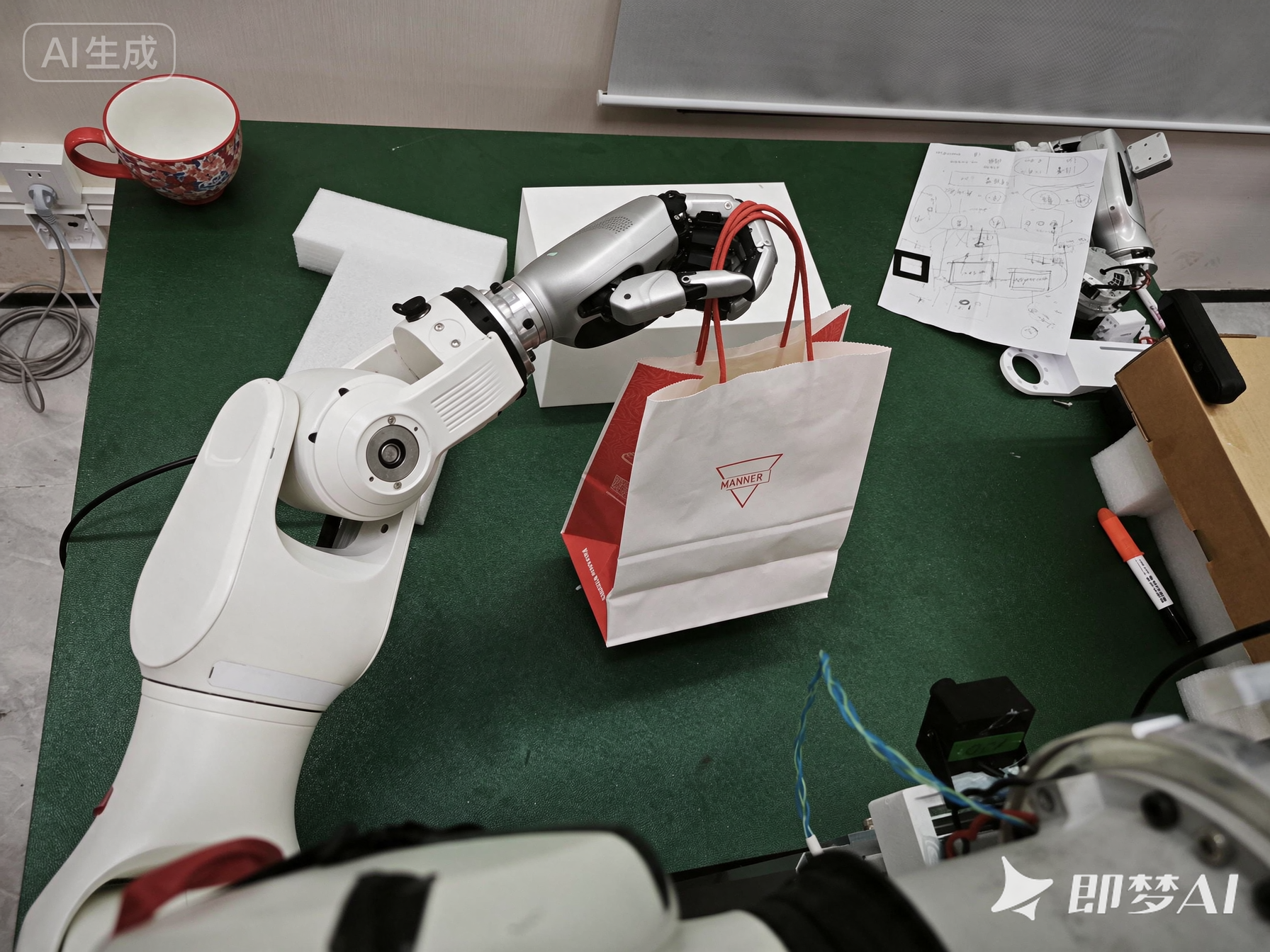}};
    \draw[iris arrow,irisSea] (vlm.east) -- (picked.west);
    \node at (6.85,-6.86) {Intent $c^\star$};
    \node[font=\irisRegular{8.1},text=irisSea] at (3.91,-7.37)
      {Task completion $\rightarrow$ Contact stability $\rightarrow$ Posture naturalness};
    \path[iris card,draw=irisCopper] (.17,-7.81) rectangle (7.64,-9.84);
    \node[font=\irisBold{9},align=left,anchor=west] at (.35,-8.81)
      {Gesture\\references};
    \foreach \x/\obj/\name in {2.88/pen/Pinch,4.73/cup/{Handle grasp},6.58/scissors/Threading}{
      \node at (\x,-8.56) {\includegraphics[width=1.64cm]{figures/slide9_\obj _reference.png}};
      \node at (\x,-9.53) {\name};
    }

    \node[iris label] at (8.29,-4.73) {Point cloud};
    \node[iris label] at (13.47,-4.73) {Blender scene};
    \node (cloud) at (9.45,-5.99) {\includegraphics[width=2.31cm]{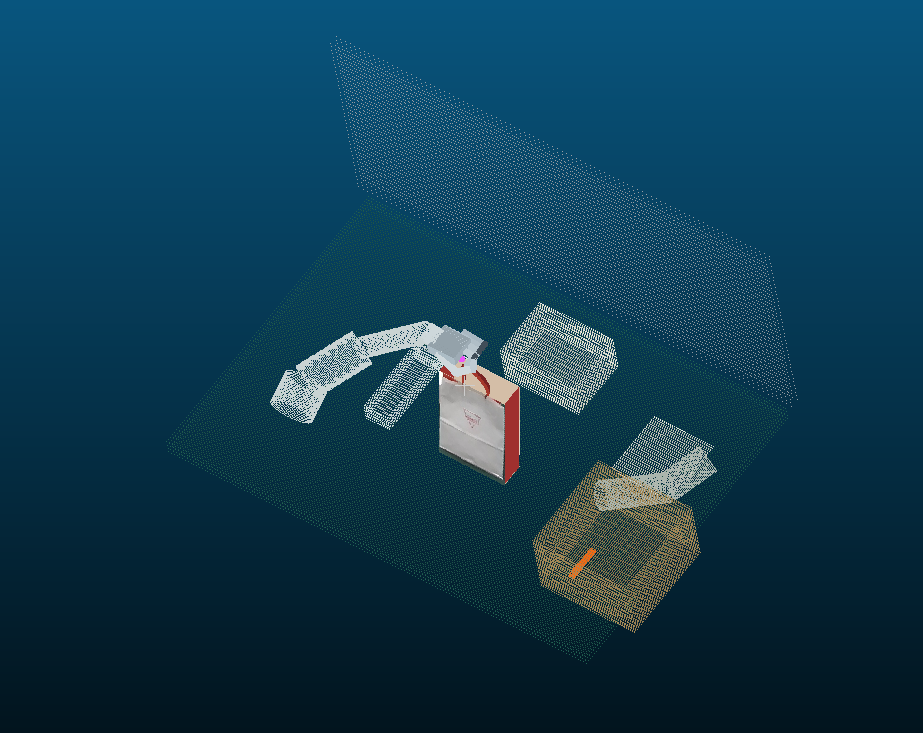}};
    \node (scene) at (14.51,-5.99) {\includegraphics[width=3.33cm]{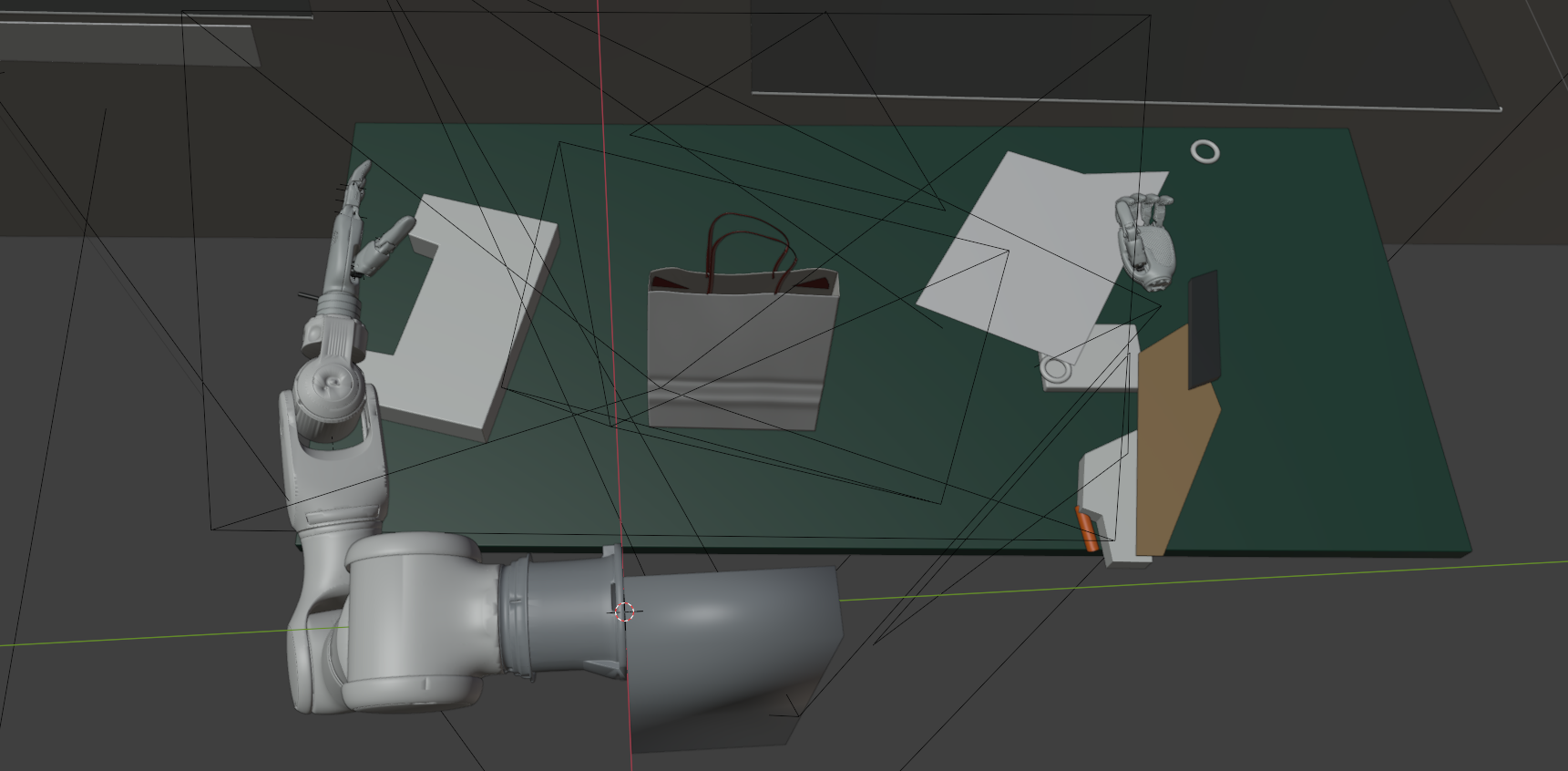}};
    \node[iris card,draw=irisFern,minimum width=1.58cm,minimum height=1.28cm]
      (tools) at (11.73,-5.99) {{\irisBold{9}Tool calls}\\Fit parts\\and render};
    \draw[iris arrow,irisSteel] (cloud.east) -- (tools.west);
    \draw[iris arrow,irisSteel] (tools.east) -- (scene.west);
    \node[iris card,draw=irisFern,minimum width=2.78cm,minimum height=.53cm,
      font=\irisBold{8.6}] (check) at (14.51,-7.30) {Precision checks};
    \draw[iris arrow,irisSteel] (scene.south) -- (check.north);
    \draw[iris arrow,irisSteel,dashed] (check.west) -| (tools.south);
    \node[anchor=west,text=irisSteel] at (8.29,-7.36) {Retry failed meshes};
    \draw[iris arrow,irisSteel] (check.south) -- (14.51,-7.80);
    \fill[irisLeaf!53] (8.08,-7.80) rectangle (16.36,-8.36);
    \node[iris label] at (8.28,-8.08) {Physical selection};
    \node[anchor=east] at (16.15,-8.08) {Intent $c^\star$ + calibrated scene};
    \foreach \x/\id/\head/\detail in {
      9.46/pose/{Pose search}/{Contact fit and IK},
      12.22/gate/{Physical gates}/{Support, clearance},
      14.98/chunk/{Chunk review}/{Full trajectory}}{
      \node[iris card,draw=irisFern,minimum height=1.05cm,minimum width=2.39cm]
        (\id) at (\x,-9.17) {{\irisBold{9.1}\head}\\[2pt]\detail};
    }
    \draw[iris arrow,irisSteel] (pose) -- (gate);
    \draw[iris arrow,irisSteel] (gate) -- (chunk);
  \end{tikzpicture}
  \caption{System2 planning in \method. The planner tests visually ranked strategies against calibrated geometry and returns a verified action chunk and contact representation. The dashed arrow to System0 marks the contact-control interface, which was inactive in the real-robot trials.}
  \label{fig:arch}
\end{figure}

In \method, the Standard Operating Procedure (SOP) planner divides an instruction into subtasks (Figure~\ref{fig:arch}). System2 independently constructs two representations that jointly guide physical search. A task keyframe specifies the intended interaction. Calibrated observations and the robot model supply the geometry for testing it. The Robot Usage Agent (RUA) harness coordinates the two stages and binds them to the active embodiment (Sec.~\ref{sec:harness}). The planner selects a visual strategy and searches for physical candidates (Sec.~\ref{sec:selection}), then compiles and validates candidate motions before selecting the final action chunk and its contact representation (Sec.~\ref{sec:compilation}). These outputs define the planning-side boundary with System0 (Sec.~\ref{sec:system0}). In this report, zero-shot refers to the absence of task-specific System1 policy training.

\subsection{Agentic SOP Orchestration and Implementation Harness}
\label{sec:harness}

System2 first decomposes an instruction into an ordered plan of subtasks. The harness then dispatches these subtasks to specialist stages---visual generation, calibrated 3D reconstruction, physical contact-strategy search, motion planning, and execution---through explicit contracts. The active embodiment determines which arm entries, hand assets, camera views, kinematic chains, workspace bounds, and action dimensions are available. The task representation and stage logic therefore remain shared across, for example, a single-arm dexterous hand and a dual-arm parallel-jaw platform.

\textbf{Contract-bounded orchestration.} The model composes a plan using a shared schema and registered tools. The runtime validates each response, enforces tool permissions and call ordering, and logs the inputs and outputs visible to the model. The robot configuration determines which capabilities each tool can use.

\textbf{Authoring references and episode planning.} The harness provides the same task-independent authoring references across tasks. These references define the plan schema, describe available skills, and give general guidance on sequencing subtasks and specifying success checks. They contain no task-specific solutions or records from previous episodes. At the start of each episode, the model uses the current instruction, observations, and robot configuration to write \texttt{task.yaml}. This file identifies the target and support objects, orders the subtasks, and specifies the skills, success checks, keyframe prompts, and action guidance for the current episode.

The runtime records observations, keyframes, scene state, plans, actions, and verification results in an append-only session log and associated files. These records support offline inspection and replay. The planner does not retrieve them as authoring references for later episodes.

\begin{figure}[t]
  \centering
  \begin{tikzpicture}[iris diagram,
    group/.style={rounded corners=5pt,line width=.72pt},
    signal/.style={font=\irisRegular{8.6},text=irisWire},
    icon/.style={line width=.8pt,draw=irisWire},
    phase/.style={iris card,minimum width=3.58cm,minimum height=.64cm,
                  font=\irisBold{9.3}}]
    \path[group,draw=irisCopper,fill=irisApricot!38] (0,0) rectangle (3.84,-2.58);
    \node[iris title,font=\irisBold{10.2}] at (.20,-.40) {Authoring References};
    \foreach \y/\item in {.99/{Plan schema},1.56/{Skill descriptions},2.13/{Sequencing rules}}{
      \begin{scope}[shift={(.43,-\y)}]
        \draw[icon,irisSea,fill=white] (-.13,-.17) -- (-.13,.17) -- (.04,.17)
          -- (.13,.08) -- (.13,-.17) -- cycle;
        \draw[irisSea,line width=.5pt] (-.065,.035) -- (.06,.035) (-.065,-.055) -- (.06,-.055);
      \end{scope}
      \node[anchor=west] at (.81,-\y) {\item};
    }
    \path[group,draw=irisRule,fill=irisGrayBg] (0,-3.04) rectangle (3.84,-5.63);
    \node[iris title] at (.25,-3.46) {Episode inputs};
    \foreach \y/\item in {4.06/{Task instruction},4.62/{Observations},5.18/{Robot configuration}}{
      \fill[irisWire] (.39,-\y) circle (.054);
      \node[anchor=west] at (.66,-\y) {\item};
    }
    \path[group,draw=irisRule,fill=irisBlueBg!55] (5.45,0) rectangle (10.95,-1.28);
    \begin{scope}[shift={(6.17,-.64)}]
      \foreach \a in {-.25,0,.25}{
        \foreach \b in {-.16,.16}{
          \draw[irisRule,line width=.55pt] (-.33,\a) -- (0,\b) -- (.33,0);
        }
        \fill[irisBlue] (-.33,\a) circle (.062);
      }
      \foreach \b in {-.16,.16}{\fill[irisTeal] (0,\b) circle (.071);}
      \fill[irisWire] (.33,0) circle (.075);
    \end{scope}
    \node[iris title] at (6.94,-.42) {Episode planner};
    \node[anchor=west] at (6.94,-.90) {Astra + schema checks};
    \draw[iris arrow,irisSea] (3.84,-.78) -- (5.45,-.78);
    \node[signal,text=irisSea] at (4.64,-.52) {Guidance};
    \draw[iris arrow] (6.01,-2.29) -- (6.01,-1.28);
    \node[anchor=west,signal] at (6.22,-1.78) {Context};
    \draw[iris arrow] (10.39,-1.28) -- (10.39,-2.29);
    \node[anchor=east,signal] at (10.18,-1.78) {task.yaml};

    \path[group,draw=irisBlue,fill=irisBlueBg,line width=.91pt]
      (5.45,-2.29) rectangle (10.95,-5.63);
    \node[iris title] at (5.76,-2.69) {System2 runtime};
    \node[anchor=east,signal,font=\irisRegular{8}] at (10.74,-2.69) {Tool contracts};
    \node[phase] (validate) at (7.55,-3.38) {Select subtask};
    \node[phase] (dispatch) at (7.55,-4.28) {Plan and execute};
    \node[phase] (verify) at (7.55,-5.18) {Check new observation};
    \draw[iris arrow] (validate) -- (dispatch);
    \draw[iris arrow] (dispatch) -- (verify);
    \draw[iris arrow,irisBlue] (verify.east) -- (10.08,-5.18)
      -- node[align=center,fill=irisBlueBg,inner ysep=2.5pt,signal] {Next or\\retry}
      (10.08,-3.38) -- (validate.east);
    \draw[iris arrow] (3.84,-4.28) -- (5.45,-4.28);
    \node[signal] at (4.65,-4.01) {Inputs};

    \path[group,draw=irisFern,fill=irisLeaf!41] (12.56,0) rectangle (16.39,-5.63);
    \node[iris title] at (12.82,-.40) {Adapters};
    \foreach \y/\titletext/\detail in {
      1.15/{Embodiment}/{Arm, hand, camera},
      2.38/{Models}/{Astra, Seedream},
      3.61/{Geometry}/{3D reconstruction,\\Blender, IK},
      4.84/{Backends}/{RoboDojo, RAX}}{
      \node[iris label] at (13.47,-\y+.12) {\titletext};
      \node[anchor=north west,inner ysep=0pt,align=left,font=\irisRegular{8.5}] at (13.47,-\y-.16) {\detail};
    }
    \begin{scope}[icon,draw=irisSteel]
      \draw (12.82,-1.35) -- (13.22,-1.35) (12.98,-1.34) -- (12.84,-1.04)
        -- (13.12,-.91) -- (13.23,-1.06);
      \draw[fill=white] (12.84,-1.04) circle (.065) (13.12,-.91) circle (.055);
      \foreach \y in {2.29,2.40,2.51}{
        \draw[fill=white] (12.79,-\y) -- (13.01,-\y+.11) -- (13.23,-\y)
          -- (13.01,-\y-.11) -- cycle;
      }
      \draw (12.81,-3.48) -- (13.01,-3.38) -- (13.21,-3.48) -- (13.21,-3.74)
        -- (13.01,-3.84) -- (12.81,-3.74) -- cycle
        (12.81,-3.48) -- (13.01,-3.58) -- (13.21,-3.48)
        (13.01,-3.58) -- (13.01,-3.84);
      \foreach \y in {4.73,4.96}{
        \draw[rounded corners=.7pt] (12.8,-\y+.08) rectangle (13.22,-\y-.08);
        \fill[irisSteel] (12.89,-\y) circle (.028);
      }
    \end{scope}
    \draw[iris arrow,irisSteel] (10.95,-4.28) -- (12.56,-4.28);
    \node[signal,text=irisSteel] at (11.75,-4.01) {Calls};
    \draw[iris arrow,irisSteel] (12.56,-5.18) -- (10.95,-5.18);
    \node[signal,text=irisSteel] at (11.75,-4.91) {Results};

    \draw[iris arrow] (8.20,-5.63) -- (8.20,-6.24);
    \path[group,fill=irisGrayBg,draw=irisRule] (0,-6.24) rectangle (9.68,-7.70);
    \begin{scope}[shift={(.71,-6.97)}]
      \draw[icon,fill=irisBlueBg] (-.35,.29) -- (-.35,-.29)
        arc[start angle=180,end angle=360,x radius=.35cm,y radius=.12cm] -- (.35,.29);
      \draw[icon,fill=white] (0,.29) ellipse (.35cm and .12cm);
      \foreach \y in {.08,-.105}{\draw[icon] (-.35,\y)
        arc[start angle=180,end angle=360,x radius=.35cm,y radius=.12cm];}
    \end{scope}
    \node[iris title] at (1.40,-6.67) {Session log};
    \node[anchor=east,signal] at (9.36,-6.67) {session.jsonl\enspace (append-only)};
    \node[anchor=west] at (1.40,-7.22) {Subtasks, tool results, checks and artifact paths};
    \draw[iris arrow,dashed] (9.68,-6.97) -- (10.86,-6.97);
    \path[group,dashed,draw=irisRule] (10.86,-6.24) rectangle (16.39,-7.70);
    \node[iris title,text=irisWire] at (11.14,-6.67) {Future learning};
    \node[anchor=west,font=\irisRegular{8.2}] at (11.14,-7.22)
      {Trace mining, replay, manual promotion};
  \end{tikzpicture}
  \caption{Implementation harness of \method. The episode planner combines task-independent authoring references with the current instruction, observations, and robot configuration to generate \texttt{task.yaml}.}
  \label{fig:harness}
\end{figure}
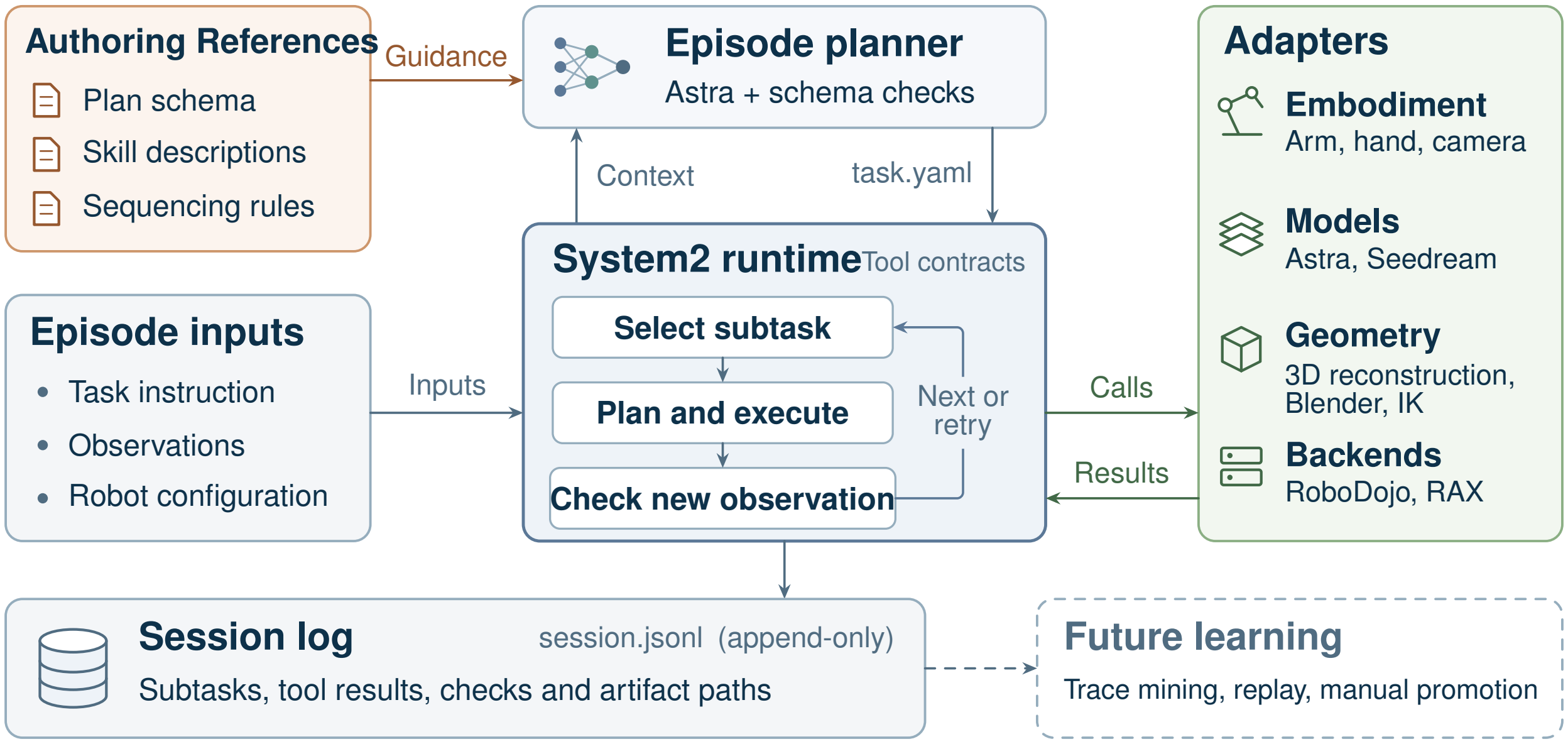

The implementation is a Python-native, specification-driven harness organized into five planes (Figure~\ref{fig:harness}): an authoring plane containing shared templates and tool contracts, a runtime plane implementing the fixed System2 stage machine, embodiment and adapter seams that bind capability backends, an append-only session log recording inputs, decisions, tool results, and artifacts, and a future learning plane for trace mining, replay, and manual promotion. These boundaries keep task authoring, runtime control, backend capabilities, and audit records separate, allowing an embodiment or model backend to be replaced without changing the surrounding stage contract.

\subsection{Two-Stage Generate-and-Select Planning}
\label{sec:selection}

\textbf{Task topology and two-stage formulation.} System2 assigns the requested interaction to one of two contact topologies. \emph{Hand-to-object} ($H{\rightarrow}O$) interactions include grasping an object, pushing it directly, or inserting fingers into an opening. In \emph{hand--object-to-object} ($HO{\rightarrow}O$) interactions, the hand uses a held object to engage another object or support, as in placing a held object, hanging it on a support, or inserting a held peg into a die. A task keyframe can express semantic and contact intent, but it cannot by itself determine metric pose, reachability, collision clearance, or force balance. System2 therefore separates \emph{visual task-keyframe selection} from \emph{physical contact selection}. The first stage chooses a keyframe that captures the intended contact strategy; the second searches for and validates an executable physical state conditioned on that keyframe. Grasping is one $H{\rightarrow}O$ instantiation of this mechanism, not its scope.

\textbf{Contact-Aware Task Keyframe Generation.} A planning model receives the task instruction, current image, active embodiment, and interaction topology, and proposes $K$ physically distinct \emph{contact strategies}\footnote{Implementation note: the current implementation uses GPT-6.2 Astra for planning, visual candidate selection, and Blender reconstruction tool-call generation, and Jimeng Seedream 5.5 for task-keyframe generation.}. The number of strategies per generation round, $K$, is configurable in both RoboDojo and real-robot trials. Each strategy may span one or more ordered keyframes. Each strategy specifies a name, participant roles, intended contact locus, and a prompt for an image-generation model. For $H{\rightarrow}O$, the strategy describes how the hand should meet the object; for $HO{\rightarrow}O$, it also describes how the held object should meet the target or support. The image-generation model anchors each \emph{task keyframe} to the current camera view and robot state. For grasping, the candidates depict distinct final grasps. Generated images contribute in two ways: they propose anthropomorphic hand postures without requiring a pre-enumerated gesture library, and they bind each gesture to an object-specific functional contact locus. From the same mechanism, the references show a fingertip pinch for a pen, a handle grasp for a handled cup, a lifting grip on the bag handles, and a two-finger threading gesture through the scissors' finger loop.

\begin{figure}[t]
  \centering
  \begin{tikzpicture}[iris diagram]
    \fill[irisBlueBg,rounded corners=3pt] (0,-.68) rectangle (2.04,-3.04);
    \fill[irisApricot!68,rounded corners=3pt] (0,-3.22) rectangle (2.04,-5.86);
    \begin{scope}[shift={(1.02,-1.38)},draw=irisWire,line width=.95pt]
      \draw[rounded corners=1.2pt] (-.34,-.21) -- (-.34,.17) -- (-.17,.17)
        -- (-.12,.26) -- (.12,.26) -- (.17,.17) -- (.34,.17)
        -- (.34,-.21) -- cycle;
      \draw (0,-.012) circle (.119);
      \fill[irisWire] (.24,.09) circle (.023);
    \end{scope}
    \node[align=center,font=\irisBold{9.5}] at (1.02,-2.29) {Observed\\scene};
    \begin{scope}[shift={(1.02,-4.03)},draw=irisSea,line width=.88pt]
      \draw[rounded corners=1.4pt] (.32,.05) -- (.32,-.24) -- (-.32,-.24)
        -- (-.32,.21) -- (.06,.21);
      \draw (-.31,-.16) -- (-.11,.02) -- (.14,-.23) (.035,-.12) -- (.15,-.025) -- (.31,-.16);
      \draw[fill=white] (.23,.35) .. controls (.25,.22) and (.28,.19) .. (.405,.175)
        .. controls (.28,.155) and (.25,.13) .. (.23,0)
        .. controls (.21,.13) and (.18,.155) .. (.055,.175)
        .. controls (.18,.19) and (.21,.22) .. cycle;
    \end{scope}
    \node[align=center,font=\irisBold{9.5}] at (1.02,-4.97) {Generated\\reference};
    \foreach \x/\obj/\name/\gesture/\ox/\oy/\ow/\gx/\gy/\gw in {
      3.92/pen/Pen/{Fingertip pinch}/178/96/265/207/118/166,
      7.50/cup/{Handled cup}/{Handle grasp}/196/81/224/219/71/163,
      11.08/bag/{Paper bag}/{Lifting grip}/205/100/263/239/107/184,
      14.66/scissors/Scissors/{Two-finger threading}/140/81/220/166/66/157}{
      \node[font=\irisBold{11}] at (\x,-.29) {\name};
      \foreach \y/\h/\u/\v/\w/\file in {
        1.86/1.18/\ox/\oy/\ow/observed.jpg,
        4.54/1.32/\gx/\gy/\gw/reference.png}{
        \begin{scope}[shift={(\x,-\y)}]
          \clip[rounded corners=3pt] (-1.71,-\h) rectangle (1.71,\h);
          \pgfmathsetmacro{\photoWidth}{430*3.42/\w}
          \node at ({(215-\u)*3.42/\w},{(\v-161.25)*3.42/\w})
            {\includegraphics[width=\photoWidth cm]{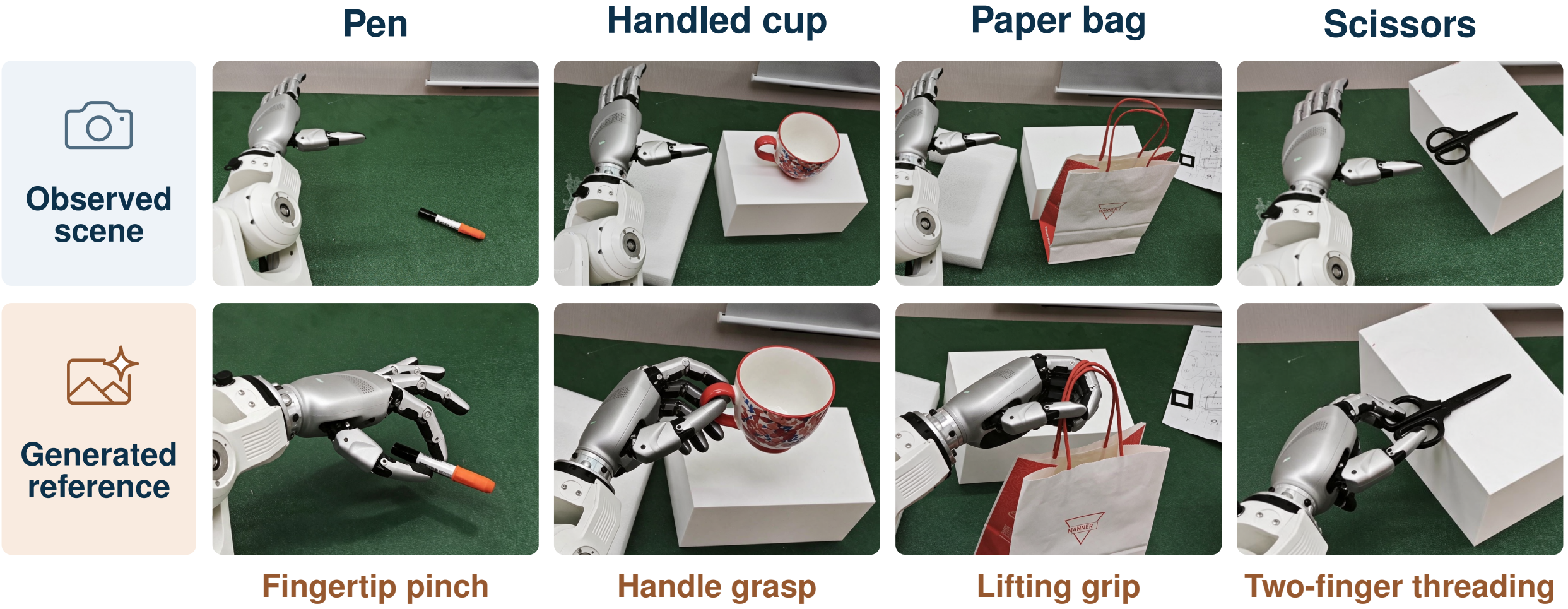}};
        \end{scope}
      }
      \node[font=\irisBold{9.4},text=irisSea] at (\x,-6.22) {\gesture};
    }
  \end{tikzpicture}
  \caption{Object-conditioned gesture references. Each column pairs an observation with a close-up of the generated keyframe. The close-up shows the intended hand posture and contact region.}
  \label{fig:gesture-comparison}
\end{figure}

The vision-language selector scores each strategy $c$ on task completion ($s_{\mathrm{task}}$), contact stability ($s_{\mathrm{contact}}$), and posture naturalness ($s_{\mathrm{nat}}$), each from 0 to 5. Every strategy, including a fallback, must satisfy the explicit task constraints. Before physical search, the selector rejects candidates that miss the target or a required contact region or relation, lack functional or load-bearing contact, show implausible postures, or contain text or watermarks. If all $K$ strategies are rejected, the planner uses context from the failed round to generate a new set of $K$ strategies. Let $\mathcal{U}$ contain the accepted strategies that have yet to undergo physical search. While $\mathcal{U}\neq\varnothing$, the planner selects
\begin{equation}
c^\star
=
\operatorname*{arg\,lex\,max}_{c\in\mathcal U}
\bigl(s_{\mathrm{task}}(c),\;s_{\mathrm{contact}}(c),\;s_{\mathrm{nat}}(c)\bigr).
\label{eq:select}
\end{equation}
The ranking rule prioritizes task completion. Contact stability breaks ties, followed by posture naturalness. The selector logs the scores and uses image similarity only if all three scores match.

\textbf{Physical contact-strategy search and selection.} The current strategy $c^\star$ supplies contact intent, participant roles, and---when image-to-hand inference is enabled---image contact points. Metric candidates are nevertheless constructed independently from the measured target mesh, calibrated cameras, Blender reconstruction, arm--hand URDF, current joints, and the transform from the hand base to the control point. For $H{\rightarrow}O$, a physical candidate specifies the hand pose, hand configuration, and arm configuration. For $HO{\rightarrow}O$, it also specifies the held object's pose relative to the hand and its intended pose at the second contact or release. The search samples strategy-specific pose priors, orientation, approach, and payload-relation parameters; fits task-relevant contacts; and solves arm inverse kinematics. Let $\mathcal{P}(c^\star)$ denote the resulting physical candidate set.

System2 first screens candidate poses in a batch. The binary tests check arm reachability $R$, agreement with the visual approach and hand posture $A$, contact geometry $G$, and task-specific support $F$. Geometry checks cover permitted contact links and locations, penetration limits, environment and self-collisions, joint limits, and table clearance. For $HO{\rightarrow}O$, the held object must also satisfy the intended contact or release relation. For grasps, the support test checks whether modeled contacts can balance gravity or support the required task direction. This quasi-static test does not certify resistance to arbitrary disturbances. The poses that pass are
\begin{equation}
\mathcal F_{\mathrm{pose}}(c^\star)=
\bigl\{p\in\mathcal P(c^\star): R(p)\land A(p)\land G(p)\land F(p)\bigr\}.
\label{eq:feasible-candidate}
\end{equation}
For O30 grasping, the planner ranks these poses lexicographically by maximum self-penetration depth within tolerance $d_{\mathrm{self}}$, maximum absolute arm-joint displacement $\Delta q_{\infty}$ from the current configuration, and geometric fit cost $J_{\mathrm{geo}}$. It retains up to $M$ poses for motion compilation ($M=8$ by default, configurable). Let $B(p)=1$ if the compiled chunk passes all required motion checks. When at least one chunk passes, the selection rule is
\begin{equation}
\begin{aligned}
\mathcal P_M(c^\star) &=
\underset{p\in\mathcal F_{\mathrm{pose}}(c^\star)}{\operatorname{Top}_{M}^{\uparrow}}
\bigl(d_{\mathrm{self}}(p),\,\Delta q_{\infty}(p),\,J_{\mathrm{geo}}(p)\bigr),\\
p^\star &= \operatorname*{arg\,lex\,min}_{p\in\mathcal P_M(c^\star),\,B(p)=1}\,\kappa(p).
\end{aligned}
\label{eq:physical-select}
\end{equation}
Here $\operatorname{Top}_{M}^{\uparrow}$ retains the smallest tuples. The final ranking key $\kappa$ uses the recorded collision and contact counts, including permitted contacts with the target, followed by $J_{\mathrm{geo}}$. A failed check disqualifies a chunk regardless of its rank. If no pose survives or no reviewed chunk passes, the planner removes $c^\star$ from $\mathcal U$ and tries the next strategy under Eq.~\eqref{eq:select}. If none remains, it issues no action.

\begin{figure}[t]
  \centering
  \begin{tikzpicture}[iris diagram,
    stage title/.style={font=\irisBold{10},align=center},
    detail/.style={font=\irisRegular{8.6},align=center},
    decision/.style={font=\irisBold{9.2},anchor=west}]
    \foreach \y/\edge/\band/\letter/\heading in {
      0/irisCopper/irisApricot/A/{Visual selection},
      -4.52/irisFern/irisLeaf/B/{Physical selection}}{
      \begin{scope}
        \clip[rounded corners=5pt] (0,\y) rectangle (16.38,\y-.72);
        \fill[\band] (0,\y) rectangle (16.38,\y-.72);
      \end{scope}
      \node[iris title] at (.22,\y-.36) {\letter\quad \heading};
    }
    \node[anchor=east] at (16.16,-.36)
      {VLM scores (0--5)\quad Task completion $\rightarrow$ Contact stability $\rightarrow$ Posture naturalness};
    \node[stage title] at (1.93,-1.11) {Grasp the cup};
    \begin{scope}
      \clip[rounded corners=2.5pt] (.20,-1.48) rectangle (3.66,-3.42);
      \node at (1.45,-1.99) {\includegraphics[width=5.85cm]{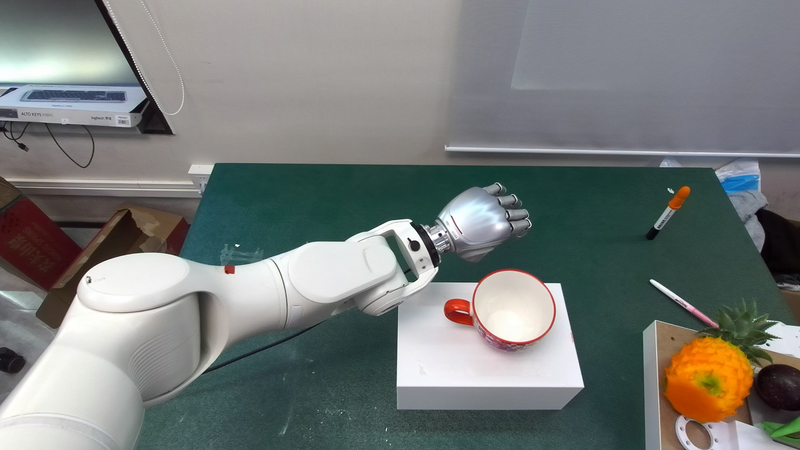}};
    \end{scope}
    \node[detail] at (1.93,-3.82) {RGB-D + robot state};
    \draw[iris arrow,irisSea] (3.73,-2.45) -- (4.14,-2.45);
    \foreach \x/\idx/\cy/\strategy/\scores/\status/\tone in {
      6.04/0/1.68/{Handle hook}/{5 / 4 / 5}/{Rank 1}/irisSteel,
      10.18/1/2.11/{Body wrap}/{3 / 3 / 3}/{Rank 2}/irisWire,
      14.32/2/1.86/{Rim pinch}/{1 / 0 / 2}/Rejected/irisRose!83!black}{
      \begin{scope}[shift={(\x,0)}]
        \node[stage title] at (0,-1.11) {\strategy};
        \begin{scope}
          \clip[rounded corners=2.5pt] (-1.81,-1.48) rectangle (1.81,-3.42);
          \node at (-.80,-\cy) {\includegraphics[width=7.05cm]{figures/cup_strategy_\idx.png}};
        \end{scope}
        \node[anchor=west,font=\irisRegular{9}] at (-1.75,-3.82) {\scores};
        \node[anchor=east,font=\irisBold{9.3},text=\tone] at (1.75,-3.82) {\status};
      \end{scope}
    }
    \draw[irisSteel,line width=1.15pt,rounded corners=3pt] (4.22,-1.47) rectangle (7.86,-3.43);
    \fill[irisSteel] (4.49,-1.76) circle (.182);
    \draw[white,line width=1.18pt] (4.405,-1.76) -- (4.47,-1.825) -- (4.58,-1.702);
    \draw[iris arrow] (1.93,-4.05) -- (1.93,-4.50);
    \draw[iris arrow,irisSteel] (6.04,-4.05) -- (6.04,-4.50);
    \node[font=\irisRegular{8.4},text=irisSea,anchor=east] at (16.15,-4.27)
      {{\irisBold{8.5}All rejected?} Regenerate using rejection feedback.};
    \node[anchor=east] at (16.16,-4.88)
      {Measured geometry + current contact intent $c^\star$};
    \node[stage title] at (1.93,-5.67) {Calibrated scene};
    \begin{scope}
      \clip[rounded corners=2.5pt] (.20,-6.01) rectangle (3.66,-7.75);
      \node at (1.32,-6.44) {\includegraphics[width=6.38cm]{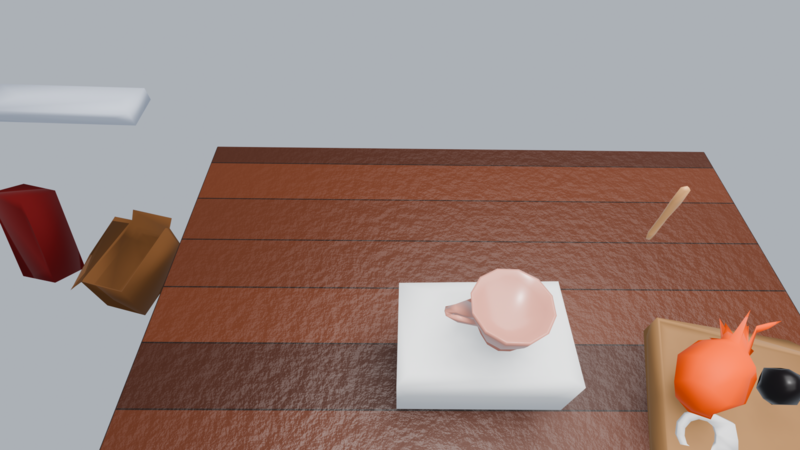}};
    \end{scope}
    \node[detail] at (1.93,-8.10) {Blender reconstruction};
    \draw[iris arrow] (3.76,-6.88) -- (4.21,-6.88);
    \node[stage title] at (6.04,-5.67) {Pose candidates};
    \begin{scope}[shift={(6.65,-6.88)}]
      \draw[irisCopper!78!black,line width=3.4pt] (-.54,.24)
        .. controls (-1.26,.36) and (-1.26,-.36) .. (-.54,-.24);
      \draw[draw=irisCopper!77!black,fill=irisApricot!38,line width=1.1pt] (0,0) circle (.71);
      \draw[irisCopper!68,fill=white,line width=.63pt] (0,0) circle (.57);
      \draw[densely dashed,irisRule!75,line width=.5pt] (-1.07,0) ++(136:1.10)
        arc[start angle=136,end angle=224,radius=1.10cm];
      \foreach \a in {-48,-24,0,24,48}{
        \begin{scope}[shift={(-1.07,0)},rotate=\a]
          \fill[irisBlue] (-1.10,0) circle (.047);
          \draw[irisBlue!85,line width=.65pt] (-1.10,0) -- (-.65,0);
          \draw[irisBlue!90,line width=1pt] (-.39,.075) -- (-.65,.075) -- (-.65,-.075) -- (-.39,-.075);
          \draw[irisRule,densely dotted,line width=.56pt] (-.40,0) -- (-.08,0);
        \end{scope}
      }
      \fill[irisSea] (-1.065,0) circle (.074);
    \end{scope}
    \node[detail] at (6.04,-8.10) {Contact fitting and IK};
    \draw[iris arrow] (7.72,-6.88) -- (8.23,-6.88);
    \node[stage title] at (10.16,-5.67) {Feasibility checks};
    \foreach \y/\test in {6.22/{Pose and support},6.77/{Keep top $M$ poses},7.32/{Check motion chunks}}{

      \node[anchor=west,font=\irisRegular{8.7}] at (8.92,-\y) {\test};
    }
    \begin{scope}[draw=irisSteel,line width=.76pt]
      \draw (8.43,-6.13) -- (8.43,-6.31) (8.77,-6.13) -- (8.77,-6.31)
        (8.43,-6.22) -- (8.77,-6.22);
      \fill[irisSteel] (8.60,-6.22) circle (.048);
      \draw (8.46,-6.87) -- (8.59,-6.70) -- (8.76,-6.77);
      \draw[fill=white] (8.59,-6.70) circle (.058);
      \draw (8.43,-7.40) .. controls (8.52,-7.02) and (8.68,-7.59) .. (8.77,-7.24);
      \fill[irisSteel] (8.43,-7.40) circle (.038) (8.77,-7.24) circle (.038);
    \end{scope}
    \node[detail] at (10.16,-8.10) {Any feasible candidate?};
    \draw[iris arrow,irisSteel] (12.01,-6.88) -- (12.28,-6.88) |- (12.85,-6.14);
    \draw[iris arrow,irisRose!85!black] (12.28,-6.88) |- (12.85,-7.66);
    \fill[irisWire] (12.28,-6.88) circle (.046);
    \node[decision,text=irisSteel] at (13.00,-6.14) {Yes\enspace Select $p^\star$};
    \node[detail,anchor=west,align=left] at (13.00,-6.78) {Contacts + verified\\arm--hand chunk};
    \node[decision,text=irisRose!85!black] at (13.00,-7.66) {No\enspace Try next};
    \node[detail,anchor=west] at (13.00,-8.10) {Skip rejected strategies};
    \draw[iris arrow,irisRose!85!black,dashed] (14.56,-8.36) -- (14.56,-8.68)
      -- node[fill=white,inner xsep=4pt,font=\irisRegular{8.5},text=irisRose!85!black]
         {Next ranked strategy, if available} (6.04,-8.68) -- (6.04,-8.36);
  \end{tikzpicture}
  \caption{Two-stage selection for a cup grasp with no specified contact region ($K=3$). \textbf{(A)} The selector ranks the handle hook above the body wrap and rejects the rim pinch. If all candidates are rejected, the planner generates a new set using the rejection feedback. \textbf{(B)} If the hook fails the physical checks, the planner tries the body wrap. For the handle-only task in Table~\ref{tab:real-success}, the selector excludes the body wrap before physical search.}
  \label{fig:genselect}
\end{figure}

\textbf{Why the separation matters.} In Figure~\ref{fig:genselect}, the selector prefers the handle hook. The generated opening may differ in size from the real one. Physical search therefore fits the robot fingers to the reconstructed handle and checks clearance along the approach. Visual ranking determines the search order. Physical checks determine whether a motion can be issued.

\begin{figure}[t]
  \centering
  \setlength{\fboxsep}{0pt}
  \setlength{\fboxrule}{0.5pt}
  \begin{minipage}[t]{0.31\textwidth}
    \centering
    \fcolorbox{black!20}{white}{%
      \includegraphics[width=\dimexpr\linewidth-2\fboxrule\relax]{figures/cup_input_panel.png}}
    \\[3pt]
    {\small\bfseries Sensing}\\[-2pt]
    {\scriptsize ZED head RGB-D observation}
  \end{minipage}\hfill
  \begin{minipage}[t]{0.31\textwidth}
    \centering
    \fcolorbox{black!20}{white}{%
      \includegraphics[width=\dimexpr\linewidth-2\fboxrule\relax]{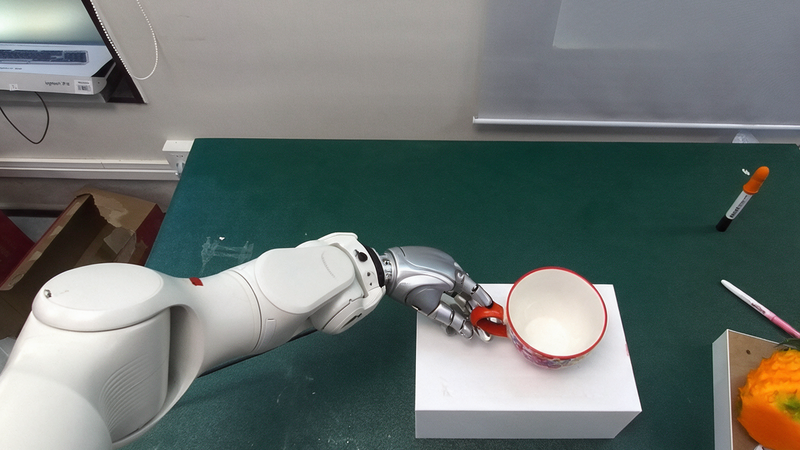}}
    \\[3pt]
    {\small\bfseries Visual contact intent}\\[-2pt]
    {\scriptsize Selected generated keyframe $c^\star$}
  \end{minipage}\hfill
  \begin{minipage}[t]{0.31\textwidth}
    \centering
    \fcolorbox{black!20}{white}{%
      \includegraphics[width=\dimexpr\linewidth-2\fboxrule\relax]{figures/cup_reconstruction_panel.png}}
    \\[3pt]
    {\small\bfseries 3D geometry}\\[-2pt]
    {\scriptsize Objects and support; hand pose omitted}
  \end{minipage}
  \caption{Representative real-robot $H{\rightarrow}O$ planning example for cup-handle grasping on the AR5/O30 station. Left: actual ZED head RGB-D observation. Middle: selected generated task keyframe in which the hand encloses the exposed red handle; the image is used only as visual contact intent. Right: calibrated Blender reconstruction of object and support geometry from the same measured observation. The reconstruction focuses on the measured object and support geometry. The robot hand is omitted for clarity.}
  \label{fig:real-example}
\end{figure}

\subsection{From Task Keyframe to an Executable Plan}
\label{sec:compilation}

\begin{figure}[!b]
  \centering
  \begin{tikzpicture}[iris diagram,
    view label/.style={font=\irisBold{9.8}},
    section band/.style={rounded corners=4pt},
    chart text/.style={font=\irisRegular{8.3},anchor=west}]
    \fill[section band,irisApricot] (0,0) rectangle (16.38,-.68);
    \node[iris title] at (.22,-.34) {A\quad RGB-D reconstruction};
    \node[anchor=east] at (16.16,-.34) {Real robot\quad Single head camera};
    \node[view label] at (1.80,-1.06) {Color image};
    \node[view label] at (5.34,-1.06) {Aligned depth};
    \node[view label] at (8.88,-1.06) {Point cloud};
    \node[view label] at (14.00,-1.06) {Fitted mesh};
    \begin{scope}[shift={(.13,-1.39)}]
      \clip[rounded corners=2.5pt] (0,0) rectangle (3.34,-2.04);
      \begin{scope}[x=.00666667cm,y=-.00666667cm,shift={(-1092,-642)}]
        \node[anchor=north west] at (0,0) {\includegraphics[width=12.80cm]{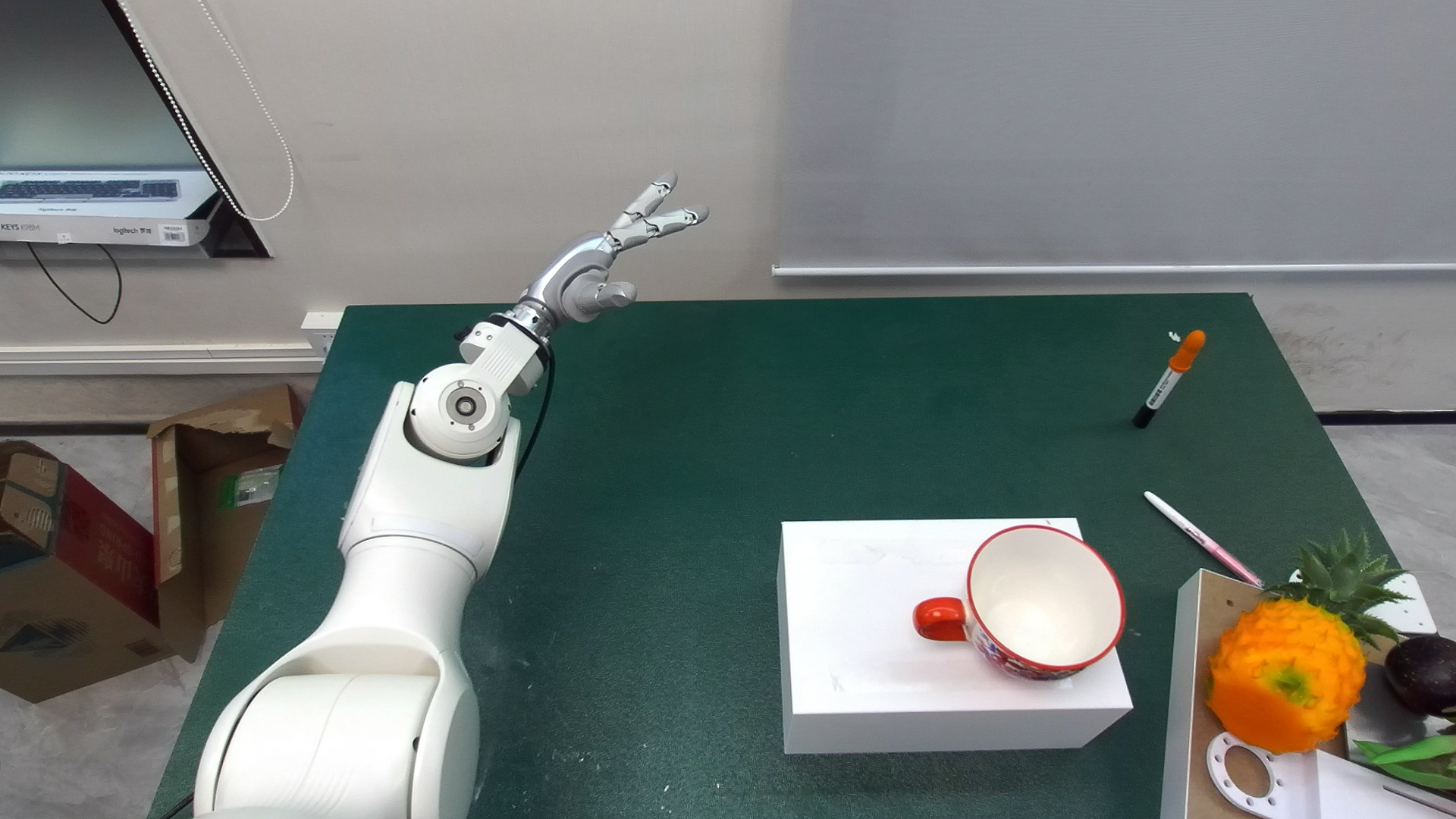}};
        \def\cupedge{(1275,792) (1274,768) (1279,744) (1290,723) (1308,707) (1330,696) (1354,692) (1378,694) (1404,702) (1429,716) (1450,735) (1468,760) (1479,784) (1484,807) (1482,828) (1476,846) (1464,862) (1445,877) (1423,889) (1397,897) (1374,897) (1347,891) (1321,880) (1299,864) (1280,846) (1257,845) (1226,845) (1212,840) (1205,830) (1203,814) (1206,801) (1216,793) (1234,788) (1254,787) (1268,789)}
        \draw[irisNavy,line width=1.4pt] plot coordinates {\cupedge} -- cycle;
        \draw[yellow!65!white,line width=.84pt] plot coordinates {\cupedge} -- cycle;
      \end{scope}
    \end{scope}
    \foreach \x/\file in {5.34/depth,8.88/points,14.00/mesh}{
      \begin{scope}[shift={(\x,-2.41)}]
        \clip[rounded corners=2.5pt] (-1.67,-1.02) rectangle (1.67,1.02);
        \node at (0,0) {\includegraphics[width=3.34cm]{figures/rgbd_\file.pdf}};
      \end{scope}
    }
    \draw[iris arrow] (10.76,-2.41) -- (11.91,-2.41);
    \node[font=\irisRegular{8.6}] at (11.31,-2.13) {Fit};

    \begin{scope}[shift={(0,-3.69)}]
      \fill[section band,irisBlueBg] (0,0) rectangle (16.38,-.68);
      \node[iris title] at (.22,-.34) {B\quad Multi-view reconstruction};
      \node[anchor=east] at (16.16,-.34) {RoboDojo\quad Three calibrated cameras};
    \foreach \x/\camera/\labeltext/\u/\v/\scale/\rim in {
      1.80/head/{Head camera}/257/175/.0186/{(230,173) (232,165) (238,159) (245,156) (254,155) (263,156) (271,161) (276,167) (277,174) (274,181) (269,186) (261,190) (252,191) (243,188) (236,184) (232,179)},
      5.34/left_wrist/{Left wrist}/205/299/.0133/{(163,299) (165,288) (172,277) (183,269) (196,265) (210,264) (224,267) (237,274) (246,283) (250,294) (247,305) (240,316) (229,325) (216,331) (202,333) (189,330) (177,323) (169,313) (165,306)},
      8.88/right_wrist/{Right wrist}/270/207/.0154/{(232,201) (234,193) (240,186) (249,181) (260,179) (271,180) (282,183) (291,189) (297,196) (298,203) (295,210) (288,216) (278,220) (267,222) (256,220) (246,216) (238,211) (234,206)}}{
      \node[view label] at (\x,-1.06) {\labeltext};
      \begin{scope}[shift={(\x,-2.41)}]
        \clip[rounded corners=2.5pt] (-1.67,-1.02) rectangle (1.67,1.02);
        \begin{scope}[x=\scale cm,y=-\scale cm,shift={(-\u,-\v)}]
          \pgfmathsetmacro{\imagewidth}{640*\scale}
          \node[anchor=north west] at (0,0)
            {\includegraphics[width=\imagewidth cm]{figures/bowl_\camera.png}};
          \draw[irisNavy,line width=1.4pt] plot coordinates {\rim} -- cycle;
          \draw[yellow!65!white,line width=.84pt] plot coordinates {\rim} -- cycle;
        \end{scope}
      \end{scope}
    }
    \draw[iris arrow] (10.76,-2.41) -- (11.91,-2.41);
    \node[font=\irisRegular{8.6}] at (11.31,-2.13) {Fit};
    \node[view label] at (14.00,-1.06) {Fitted mesh};
    \begin{scope}[shift={(14.00,-2.01)},x=.026cm,y=.026cm]
      \fill[irisTealBg] (0,0) ellipse [x radius=53.629,y radius=21.452];
      \foreach \r/\z/\R/\Z in {51.769/-.495/49.043/-19.796,49.043/-19.796/29.733/-46.842}{
        \foreach \i in {0,15,...,165}{
          \pgfmathtruncatemacro{\shade}{28+22*sin(\i)}
          \path[draw=irisTeal!80!irisNavy,line width=.29pt,fill=irisTeal!\shade]
            ({\r*cos(\i)},{.4*\r*sin(\i)+.9165*\z}) --
            ({\r*cos(\i+15)},{.4*\r*sin(\i+15)+.9165*\z}) --
            ({\R*cos(\i+15)},{.4*\R*sin(\i+15)+.9165*\Z}) --
            ({\R*cos(\i)},{.4*\R*sin(\i)+.9165*\Z}) -- cycle;
        }
      }
      \foreach \r/\z/\R/\Z in {53.629/0/52.387/-19.796,52.387/-19.796/44.077/-42.067,44.077/-42.067/33.117/-51.296}{
        \foreach \i in {180,195,...,345}{
          \pgfmathtruncatemacro{\shade}{60+26*cos(\i-10)}
          \path[draw=irisSteel!55!irisNavy,line width=.31pt,fill=irisTeal!\shade]
            ({\r*cos(\i)},{.4*\r*sin(\i)+.9165*\z}) --
            ({\r*cos(\i+15)},{.4*\r*sin(\i+15)+.9165*\z}) --
            ({\R*cos(\i+15)},{.4*\R*sin(\i+15)+.9165*\Z}) --
            ({\R*cos(\i)},{.4*\R*sin(\i)+.9165*\Z}) -- cycle;
        }
      }
      \draw[irisNavy,line width=.75pt] (0,0) ellipse [x radius=53.629,y radius=21.452];
    \end{scope}

    \end{scope}

    \fill[section band,irisLeaf] (0,-7.38) rectangle (16.38,-8.06);
    \node[iris title] at (.22,-7.72) {C\quad Blender validation};
    \node[anchor=east] at (16.16,-7.72) {90th-percentile contour error / limit (px)};
    \foreach \x/\file/\cx/\cy/\w in {
      1.56/rgbd_render/-1.44/.95/7.55,9.88/bowl_render/-.08/.13/3.54}{
      \begin{scope}[shift={(\x,-9.21)}]
        \clip[rounded corners=2pt] (-1.43,-.92) rectangle (1.43,.92);
        \node at (\cx,\cy) {\includegraphics[width=\w cm]{figures/\file.png}};
      \end{scope}
    }
    \begin{scope}[shift={(8.03,-7.7525)},x=.00553125cm,y=-.00553125cm]
      \foreach \u/\v in {276.94/171.74,271.38/159.50,255.78/154.64,238.66/159.50,
                        229.30/171.74,233.76/184.71,250.24/190.31,268.46/184.71}{
        \filldraw[fill=yellow!65!white,draw=irisNavy,line width=.24pt] (\u,\v) circle[radius=.80pt];
      }
    \end{scope}
    \draw[irisRule!60] (8.19,-8.33) -- (8.19,-10.11);
    \foreach \x/\y/\id/\err/\lim/\tone in {
      3.27/8.94/{Outline}/7.81/15.53/irisSea,
      3.27/9.62/{Inner rim}/2.83/15.53/irisSea,
      11.54/8.64/{Head}/1.41/4.06/irisWire,
      11.54/9.21/{Left wrist}/3.61/7.03/irisWire,
      11.54/9.78/{Right wrist}/2.90/5.66/irisWire}{
      \begin{scope}[shift={(\x,-\y)}]
        \node[chart text] at (0,0) {\id};
        \draw[irisRule!32,line width=2.6pt] (1.79,0) -- (2.87,0);
        \draw[\tone,line width=2.6pt] (1.79,0) -- ++({1.08*\err/\lim},0);
        \draw[irisNavy,line width=.78pt] (2.87,-.083) -- (2.87,.083);
        \node[chart text] at (3.06,0) {\err\ / \lim};
      \end{scope}
    }
    \fill[section band,irisGrayBg] (.13,-10.32) rectangle (16.25,-11.01);
    \node[anchor=west,text=irisSea] at (.35,-10.66) {Rebuild failed meshes};
    \draw[iris arrow,irisSea,dashed] (5.88,-10.66) -- (4.04,-10.66);
    \node[font=\irisBold{9.5}] at (7.96,-10.66) {Precision checks};
    \draw[iris arrow,irisSteel] (10.04,-10.66) -- (11.47,-10.66);
    \node[anchor=east,text=irisSteel] at (16.03,-10.66) {Proceed to contact search};
  \end{tikzpicture}
  \caption{Calibrated scene reconstruction. \textbf{(A)} A single RGB-D camera supplies the cup's color and depth. Gray regions in the depth map lack valid samples. \textbf{(B)} Three calibrated views constrain the same bowl rim in RoboDojo. \textbf{(C)} Bars show contour errors relative to their individual limits. Both scenes passed validation. Hidden surfaces remain estimates.}
  \label{fig:reconstruction}
\end{figure}

\textbf{Calibrated scene reconstruction.} The selected task keyframe supplies contact intent. As shown in Figure~\ref{fig:reconstruction}, System2 combines calibrated RGB-D or multi-view observations, robot state, and visible-part segmentation to measure depth-supported landmarks, contours, holes, apertures, rims, and occluders. The planning model acts as the Blender reconstruction operator: it emits structured tool calls for closed object meshes and completes unobserved surfaces from symmetry, proportion, and part continuity, marking them as estimates. The runtime aligns the proposed meshes with part clouds, depth probes, landmarks, and support constraints, executes accepted calls in headless Blender, and applies projection, silhouette, surface, depth, URDF, and camera precision gates. Failed objects are regenerated individually. The resulting calibrated scene is authoritative for collision checking, reachability, and contact placement.

Within an episode, later subtasks reuse the calibrated scene and update the poses of objects that have moved. Where deployment settings permit cross-episode reuse, the planner can also retain unchanged tabletop, robot, and object geometry across related scenes. In our RoboDojo Agent Track evaluation, reuse is confined to the current episode.

\textbf{Embodiment-conditioned action planning.} Planning starts from per-arm Cartesian waypoints and hand commands. Each waypoint specifies a 7-vector end-effector pose (position and quaternion) and an opening command; task-level dexterous execution may additionally attach a gesture or an embodiment-specific hand-joint target. \texttt{EmbodimentSpec} generates the base action schema: each configured arm contributes a 7-vector end-effector pose and a hand-opening vector whose dimension is declared by its hand specification (one in the current configurations). Execution may then attach an embodiment-specific hand command. An X5A configuration uses a 6-axis arm and a scalar jaw command per arm; an AR5/O30 configuration uses a 7-axis arm and may execute a 20-joint O30 target or named gesture, with scalar opening retained as a fallback. The resulting compiled key state is
\begin{equation}
x_t
=
\Bigl\{
\bigl(q_{a,t}\in\mathbb{R}^{d_a},\;h_{a,t}\in\mathcal{H}_a\bigr)
\Bigr\}_{a\in\mathcal{A}},
\label{eq:keystate}
\end{equation}
where $\mathcal{A}$ is the configured arm set, $d_a$ is that arm's degree of freedom, and $\mathcal{H}_a$ is the hand command space selected by the embodiment. There is no universal 6-channel hand vector, and the current action contract carries no explicit per-segment duration field. A chunk is an ordered sequence of discrete execution steps: the simulator advances it at a fixed control rate, while the real-robot backend dispatches its arm and hand commands sequentially.

\begin{figure}[H]
  \centering
  \begin{minipage}[t]{0.49\textwidth}
    \centering
    {\small\sffamily\bfseries\color{irisSand!85!black}A\quad Thumb distal side $\rightarrow$ lower hole wall}
  \end{minipage}\hfill
  \begin{minipage}[t]{0.49\textwidth}
    \centering
    {\small\sffamily\bfseries\color{irisTeal!88!black}B\quad Index-fingertip edge $\rightarrow$ upper hole rim}
  \end{minipage}\\[4pt]
  \includegraphics[width=\textwidth]{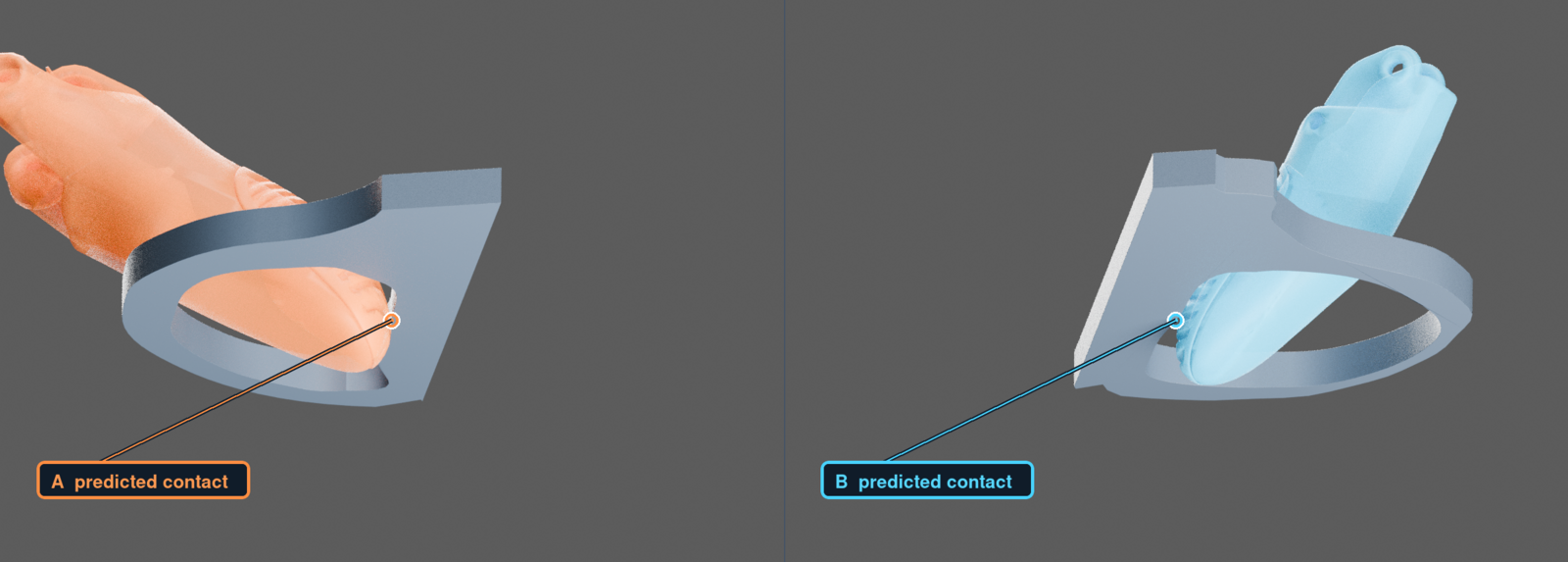}
  \caption{Contact representation for a scissors-threading task. The representation records the participating surfaces, predicted contact locus, and relative geometry: (A) the thumb distal side against the lower inner wall of the hole, and (B) the index-fingertip edge against the upper inner rim. Modeled pre-contact gaps are 0.13\,mm and 0.50\,mm, respectively. Circles mark magnified nearest-point projections rather than measured contact areas; physical contact and stability require feedback confirmation.}
  \label{fig:contact-representation}
\end{figure}

\begingroup\displaywidowpenalty=10000
\textbf{Continuous joint compilation.} Cartesian waypoints are not dispatched sparsely to a position-controlled arm. Each segment is converted to joints by inverse kinematics initialized from the previous solution, then subdivided so that consecutive arm targets remain close and remain on the same IK branch. The compiled path is accepted only when forward kinematics matches the target and all joint, clearance, and collision checks pass:
\begin{equation}
q_{a,t}
=
\operatorname{IK}_{\mathrm{near}}\!\left(T_{a,t};\,q_{a,t-1}\right)
\quad
\text{s.t.}\quad
\begin{cases}
\lVert \mathrm{FK}(q_{a,t})-T_{a,t}\rVert \leq \epsilon_{\mathrm{IK}},\\
q_{a,t}\in[q_{\min},q_{\max}],\\
\mathcal{C}(q_{a,t},T_{a,t})\geq\delta,\\
\lVert q_{a,t}-q_{a,t-1}\rVert_{\infty}\leq\eta,
\end{cases}
\label{eq:feas}
\end{equation}
where $\mathcal{C}$ denotes the applicable collision and clearance condition and $\eta$ bounds the per-step joint increment. System2 returns two coupled outputs: the verified arm--hand command chunk and the contact representation selected during physical search. The latter specifies the participants, contact loci, and relative geometry for a hand--object ($H{\rightarrow}O$) contact or for the object--object relationship between the held object and the target or support in an $HO{\rightarrow}O$ task. Figure~\ref{fig:contact-representation} shows an example from a scissors-threading task. Together, these outputs define the interface to System0.

\endgroup
\FloatBarrier

\subsection{System0 Boundary}
\label{sec:system0}

\textbf{Scope.} System0 is the architecture's contact-control layer. It was disabled in the real-robot trials. System2 plans the trajectory, checks geometry and task-specific support, and reviews each completed chunk using a fresh observation. The robot backend checks command tracking during execution. These checks do not implement a real-time contact loop. We will report the effect of integrating System0 separately.

\section{Experiments}
\label{sec:experiments}

We evaluate the complete planning and execution workflow on four RoboDojo tasks (Sec.~\ref{sec:exp-sim}). We then describe how we assess task success on the real robot and examine planning time, token expenditure, and scene reuse (Sec.~\ref{sec:exp-real}).

\subsection{Simulation Experiments}
\label{sec:exp-sim}

\subsubsection{RoboDojo Task Performance}
\label{sec:exp-robodojo}

\textbf{Evaluation protocol.} We evaluate a four-task subset of RoboDojo with 10 episodes per task (40 total), one task each from Generalization, Precision, Long-Horizon, and Memory. We ran all 10 Stack Bowl episodes zero-shot on standard layouts, without training a task-specific policy. Each episode reconstructs its scene from current observations, with no asset reuse across episodes or tasks.

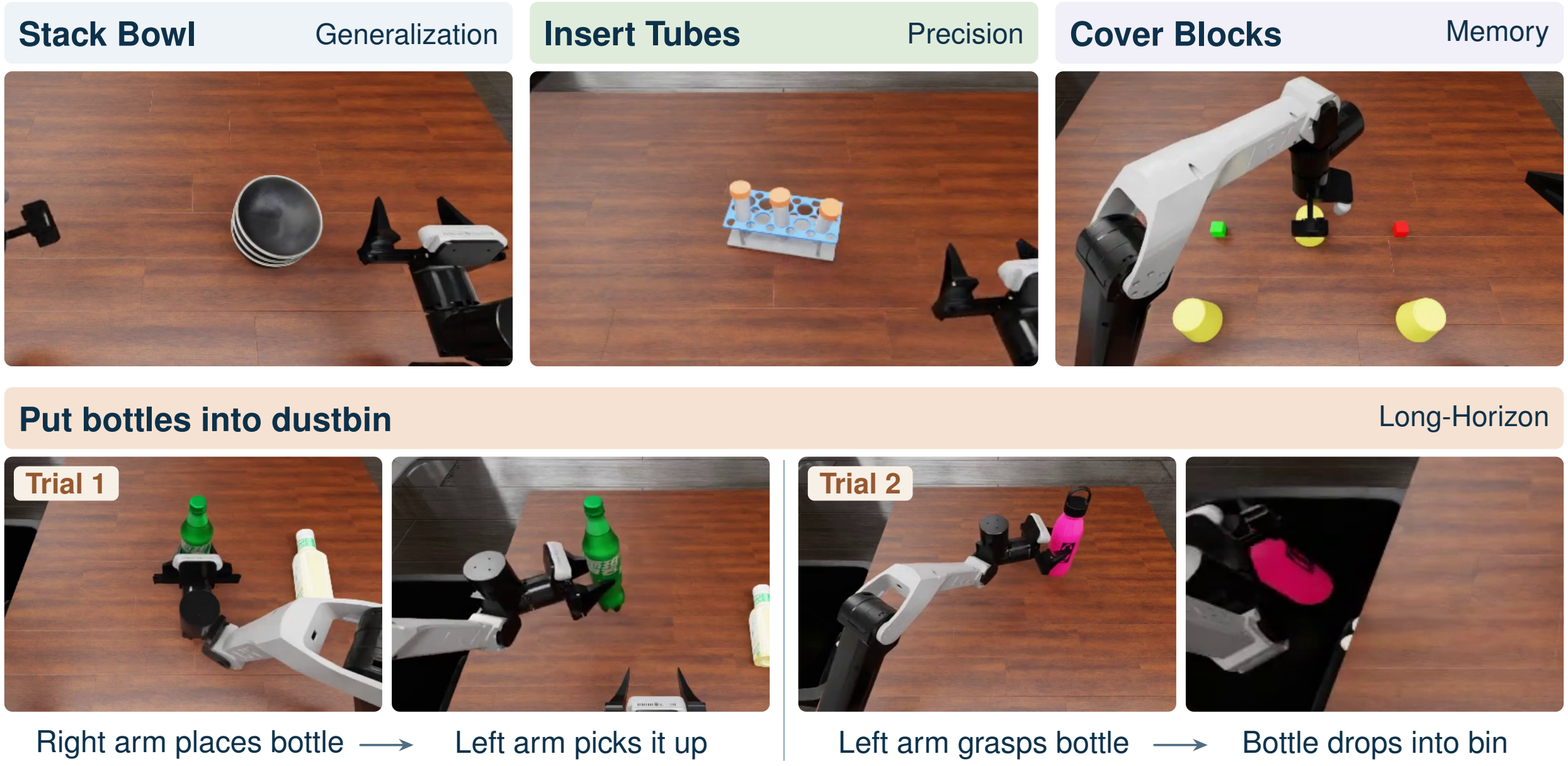
\begin{figure}[t]
  \centering
  \begin{tikzpicture}[iris diagram]
    \newcommand{\dojoView}[8]{%
      \begin{scope}[shift={(#1,#2)}]
        \clip[rounded corners=2.4pt] (0,0) rectangle (#3,-#4);
        \node[anchor=north west] at (#5,#6)
          {\includegraphics[width=#7cm]{figures/robodojo_#8.png}};
      \end{scope}}
    \newcommand{\dojoHeading}[6]{%
      \begin{scope}[shift={(#1,#2)}]
        \fill[#4,rounded corners=2.4pt] (0,0) rectangle (#3,-.65);
        \node[iris label] at (.15,-.335) {#5};
        \node[anchor=east,font=\irisRegular{8.5}] at (#3-.15,-.335) {#6};
      \end{scope}}
    \dojoHeading{0}{0}{5.34}{irisBlueBg}{Stack Bowl}{Generalization}
    \dojoHeading{5.52}{0}{5.34}{irisLeaf}{Insert Tubes}{Precision}
    \dojoHeading{11.04}{0}{5.34}{irisLilacBg}{Cover Blocks}{Memory}
    \dojoView{0}{-.73}{5.34}{3.10}{-1.48}{1.38}{7.10}{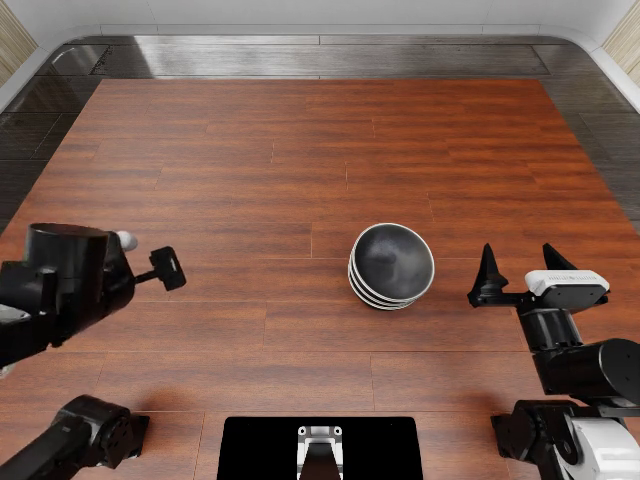}
    \dojoView{5.52}{-.73}{5.34}{3.10}{-1.38}{.78}{8.10}{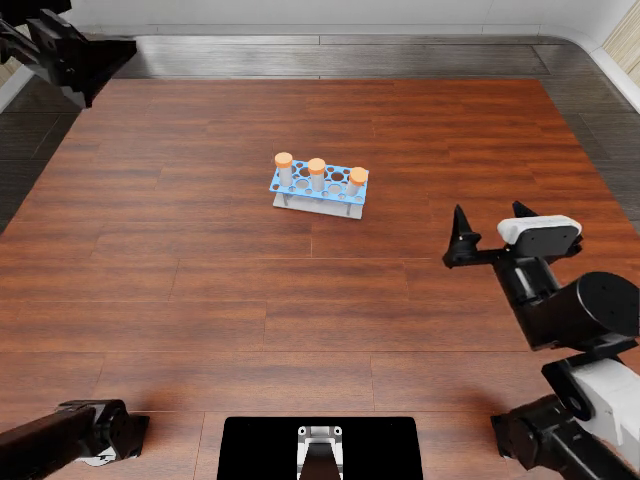}
    \dojoView{11.04}{-.73}{5.34}{3.10}{-.51}{.83}{6.36}{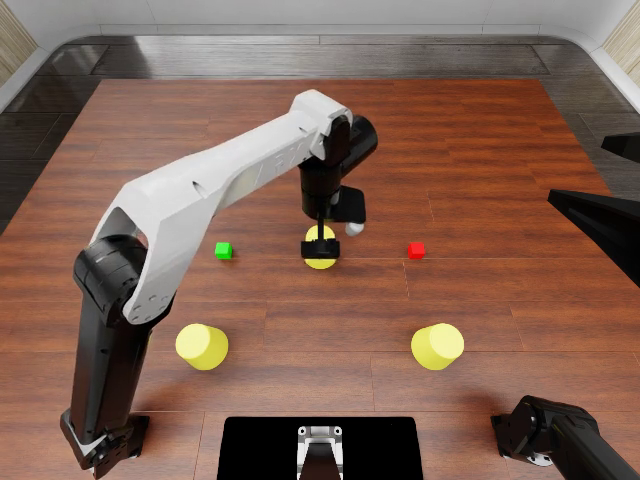}

    \dojoHeading{0}{-4.05}{16.38}{irisApricot}{Put bottles into dustbin}{Long-Horizon}
    \dojoView{0}{-4.78}{3.97}{2.68}{-1.05}{.96}{5.92}{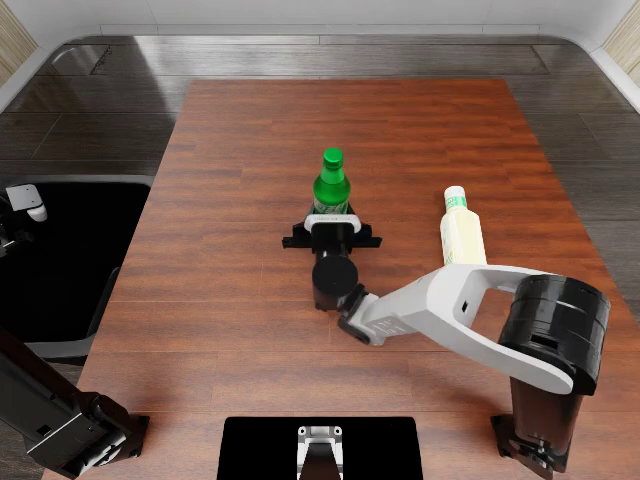}
    \dojoView{4.07}{-4.78}{3.97}{2.68}{-.32}{.38}{5.92}{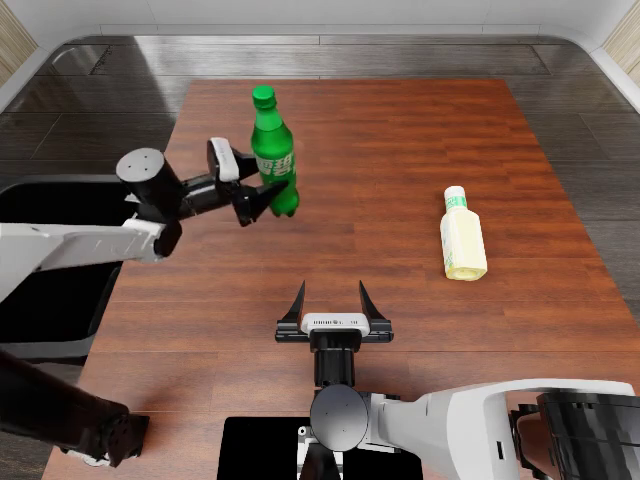}
    \dojoView{8.34}{-4.78}{3.97}{2.68}{-.48}{.32}{5.16}{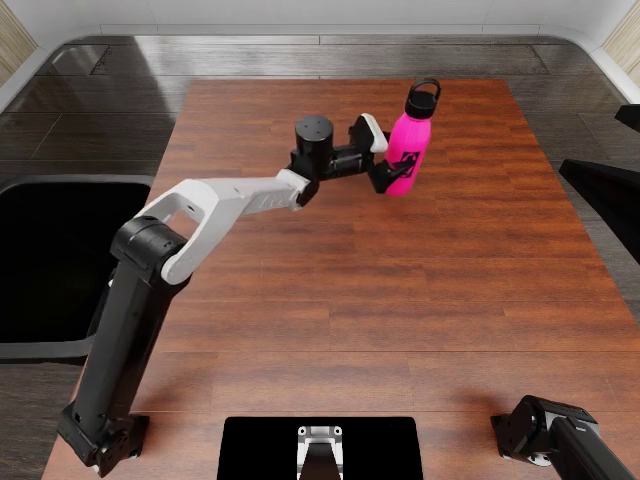}
    \dojoView{12.41}{-4.78}{3.97}{2.68}{0}{2.30}{9.60}{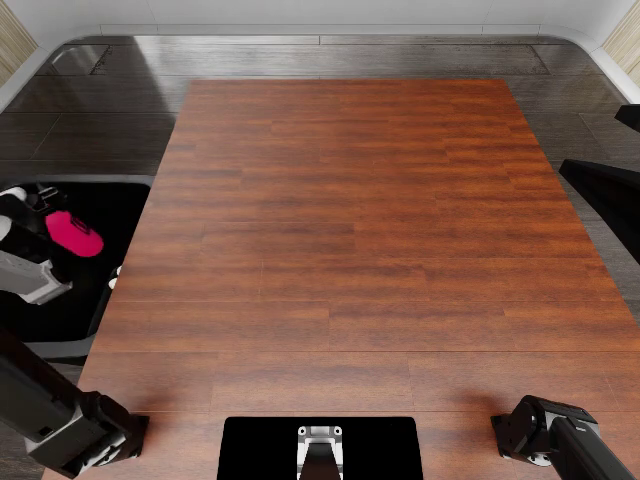}
    \draw[irisRule,line width=.45pt] (8.19,-4.82) -- (8.19,-7.97);
    \foreach \x/\trial/\first/\second in {
        0/1/Right arm places bottle/Left arm picks it up,
        8.34/2/Left arm grasps bottle/Bottle drops into bin}{
      \begin{scope}[shift={(\x,0)}]
        \node[font=\irisBold{8.5},text=irisSea,fill=irisSandBg,anchor=north west,
              rounded corners=2pt,inner xsep=3.5pt,inner ysep=2pt] at (.10,-4.88) {Trial \trial};
        \node at (1.95,-7.81) {\first};
        \draw[iris arrow] (3.74,-7.81) -- (4.30,-7.81);
        \node at (6.06,-7.81) {\second};
      \end{scope}}
  \end{tikzpicture}
  \caption{RoboDojo simulation snapshots. The top row shows the final states of Stack Bowl and Insert Tubes and an intermediate step in Cover Blocks. Each pair below shows a separate trial of Put bottles into dustbin.}
  \label{fig:robodojo-examples}
\end{figure}

\textbf{Metric.} Score is the mean process reward multiplied by 100. It gives credit for partial progress. Success rate (SR) is the fraction of episodes that meet the full task criterion. Table~\ref{tab:robodojo} reports Score alone. The mean of 90.5 applies only to the four tasks shown in Figure~\ref{fig:robodojo-examples}.

\begin{table}[ht]
\centering
\small
\renewcommand{\arraystretch}{1.18}
\setlength{\tabcolsep}{3pt}
\begin{tabular*}{\textwidth}{@{\extracolsep{\fill}}llcccc@{}}
\toprule
Task & Capability & \textbf{Ours} & GPT-6 Astra & GPT-5.5 & DeepSeek V4.1-Flash \\
\midrule
Stack Bowl & Generalization & 92.0 & 66.5 & 0.3 & 3.0 \\
Insert Tubes & Precision & 88.0 & 6.0 & 0.0 & 0.0 \\
Put bottles into dustbin & Long-Horizon & 82.0 & 35.3 & 1.3 & 2.0 \\
Cover Blocks & Memory & 100.0 & 49.3 & 0.0 & 3.0 \\
\addlinespace[2pt]
\textbf{Four-task mean} & & \textbf{90.5} & \textbf{39.3} & \textbf{0.4} & \textbf{2.0} \\
\bottomrule
\end{tabular*}
\caption{RoboDojo Score on four selected tasks, weighted equally. Baselines from Zhang et al.~\cite[Table~6]{astra} use 50 episodes per task for GPT-6 Astra and GPT-5.5 and 10 for DeepSeek V4.1-Flash. For Stack Bowl, our score covers standard layouts only. The baselines weight standard and randomized layouts equally.}
\label{tab:robodojo}
\end{table}

\textbf{Results.} The largest gap relative to the published GPT-6 Astra scores occurs on Insert Tubes, where \method scores 88.0 and GPT-6 Astra scores 6.0. The smallest gap occurs on Stack Bowl (92.0 versus 66.5), where the two evaluations differ in both episode count and layout mix. These comparisons describe the full systems on the selected tasks and cannot isolate the effect of keyframe selection.

\FloatBarrier
\subsection{Real-Robot Experiments}
\label{sec:exp-real}

\subsubsection{Setup and Execution}

\textbf{Robot platform.} The real-robot embodiment is a left ROKAE AR5 arm with seven revolute joints and one interchangeable LinkerHand, O6 or O30. The default station configuration uses the 20-DoF O30 hand and a single fixed head ZED~2i camera. The embodiment specification fixes the arm joint names and limits, tool transform, base-to-hand transform, hand model and presets, camera calibration, workspace bounds, and action dimensions. Unmodeled or inconsistent hardware configuration is rejected before execution. The ``single-depth'' perception mode uses the head RGB-D stream and requires depth-supported landmarks for each measured object and the tabletop; it does not fall back to multi-view measurements from wrist cameras.

\textbf{Tasks and success criteria.} We evaluate three task categories. \textbf{GeneralGrasp} tests whether the robot can stably grasp fruits of different shapes and sizes. \textbf{FunctionalGrasp} requires the robot to choose contact points and a hand posture that let it apply force in the direction required by the subsequent action. Tasks include grasping a cup or scissors for use, holding a parcel bag by its handle, and grasping a spray bottle with a finger aligned with the spray head. For tissue extraction, the robot must pinch the exposed edge and pull one sheet completely out of the box without tearing it or losing its grip. Both grasp categories use the hand-to-object ($H{\rightarrow}O$) topology. \textbf{Insert} is a peg--die insertion task and instantiates the hand--object-to-object ($HO{\rightarrow}O$) topology: the held peg must be transported, aligned, and inserted into the die. Task success is checked from a fresh post-execution observation and the task-specific geometric relation, rather than from command completion. Receipt of a command, exhaustion of a queue, or return of the action chunk is not treated as evidence of success.

\begin{table}[ht]
\centering
\small
\setlength{\tabcolsep}{3pt}
\renewcommand{\arraystretch}{1.22}
\begin{tabularx}{\textwidth}{@{}lc>{\raggedright\arraybackslash}p{0.24\textwidth}>{\raggedright\arraybackslash}Xcc@{}}
\toprule
\textbf{Category} & \textbf{Topology} & \textbf{Object} & \textbf{Required action} & \textbf{Successes} & \textbf{Rate} \\
\midrule
\multirow{2}{*}{\textbf{GeneralGrasp}} & \multirow{2}{*}{$H{\rightarrow}O$}
 & Pineapple, starfruit,\newline dragon fruit, mangosteen & \multirow{2}{*}{Maintain a stable grasp} & \multirow{2}{*}{10/10} & \multirow{2}{*}{$100.0\%$} \\
\midrule
\arrayrulecolor{irisBlue!48}
\multirow{5}{*}[-10pt]{\textbf{FunctionalGrasp}} & \multirow{5}{*}[-10pt]{$H{\rightarrow}O$}
 & Water cup & Grasp the handle & 5/10 & $50.0\%$ \\
\cmidrule[0.22pt](r){3-6}
 & & Scissors & Insert one finger through each handle loop & 4/10 & $40.0\%$ \\
\cmidrule[0.22pt](r){3-6}
 & & Parcel bag & Grasp the bag by its handle & 10/10 & $100.0\%$ \\
\cmidrule[0.22pt](r){3-6}
 & & Spray bottle & Align a finger with the spray head & 10/10 & $100.0\%$ \\
\cmidrule[0.22pt](r){3-6}
 & & Tissue box & Pull out one intact sheet & 9/10 & $90.0\%$ \\
\arrayrulecolor{black}
\midrule
\textbf{Insert} & $HO{\rightarrow}O$ & Peg and die & Insert the peg into the die & 8/10 & $80.0\%$ \\
\bottomrule
\end{tabularx}
\caption{Real-robot results with System0 disabled. We ran 10 trials per task. Overall, 56 of 70 trials succeeded (80.0\%).}
\label{tab:real-success}
\end{table}

\begingroup
\setlength{\intextsep}{4pt}
\begin{figure}[H]
  \centering
  \resizebox{.75\textwidth}{!}{%
  \begin{tikzpicture}[iris diagram]
    \fill[irisBlueBg,rounded corners=2.5pt] (0,0) rectangle (16.38,-.69);
    \foreach \x/\heading in {1.29/Task,4.93/Approach,9.53/Hand placement,14.13/Task execution}
      \node[font=\irisBold{10.5}] at (\x,-.35) {\heading};
    \foreach \x in {7.23,11.83}
      \draw[iris arrow] (\x-.40,-.35) -- (\x+.40,-.35);
    \foreach \y/\offset/\obj/\task/\group/\tint/\accent/\ta/\tb/\tc in {
      .80/.21/pineapple/Pineapple/GeneralGrasp/irisLeaf/irisSteel/0/30/51,
      2.95/.31/starfruit/Starfruit/GeneralGrasp/irisLeaf/irisSteel/8/20/34,
      5.21/.48/cup/{Cup handle}/FunctionalGrasp/irisApricot/irisSea/116/128/139,
      7.36/.35/spray/{Spray bottle}/FunctionalGrasp/irisApricot/irisSea/32/59/73,
      9.51/.35/tissue/{Tissue pull}/FunctionalGrasp/irisApricot/irisSea/75/100/138,
      11.77/.09/peg/{Peg and die}/Insert/irisBlueBg/irisSteel/135/141/156}{
      \begin{scope}[shift={(0,-\y)}]
        \fill[\tint,rounded corners=2.5pt] (0,0) rectangle (2.57,-2.03);
        \node[font=\irisBold{10.6}] at (1.285,-.795) {\task};
        \node[font=\irisRegular{8.5},text=\accent] at (1.285,-1.255) {\group};
        \foreach \xx/\stamp in {2.69/\ta,7.29/\tb,11.89/\tc}{
          \begin{scope}[shift={(\xx,0)}]
            \clip[rounded corners=2.5pt] (0,0) rectangle (4.48,-2.03);
            \node[anchor=north west] at (0,\offset)
              {\includegraphics[width=4.48cm]{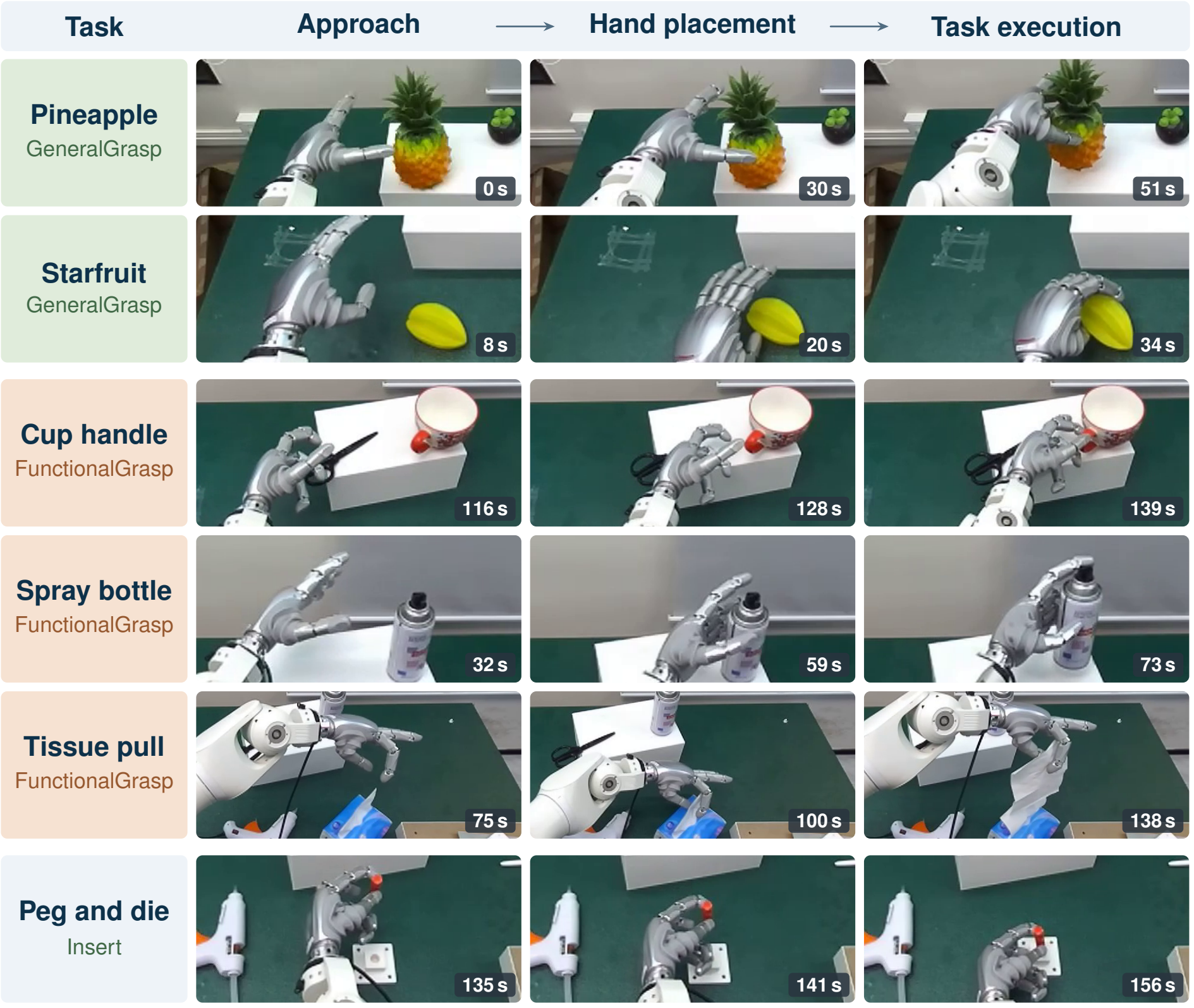}};
            \node[anchor=south east,font=\sffamily\bfseries\fontsize{7.5}{8}\selectfont,
              text=white,fill=irisInk,fill opacity=.84,text opacity=1,
              inner xsep=3pt,inner ysep=2pt,rounded corners=1.6pt]
              at (4.40,-1.95) {\stamp\,s};
          \end{scope}}
      \end{scope}}
  \end{tikzpicture}}%
  \caption{Real-robot execution with System0 disabled. Each row shows one trial from the head camera.}
  \label{fig:real-execution}
\end{figure}
\endgroup

\textbf{Execution loop.} The robot executes System2 trajectories through the RAX backend with System0 disabled. Figure~\ref{fig:real-execution} shows how the hand closes around two fruits, engages a cup handle, aligns a finger with the spray head while lifting the bottle, pulls a tissue from a box, and guides a peg into a die. Each iteration captures RGB-D, camera calibration, arm joints, TCP pose, and the commanded hand opening. System2 uses the current observation to reconstruct or update the measured scene, select a task keyframe, search or revise the physical contact state, and emit one arm--hand action chunk. The chunk is compiled as a continuous sequence of seven-axis arm targets plus an O6/O30 hand command. The ROKAE adapter checks backend configuration and motion-arming status, sends joint targets and hand commands through the RAX backend, and stops on invalid joint dimensions or backend errors. For the directly connected O30 SDK, the executor additionally checks hand readback, blocking fault bits, target match, and target reached before continuing after a commanded hand pose. These checks guard execution tracking; they are not a tactile, force, vision, or slip feedback controller.

\textbf{Fresh-observation review.} After a chunk completes, the runner does not continue from the previous belief state. It captures a new observation and invokes a System2 review that compares the current scene and robot state with the declared task relation. Failed verification can trigger a recovery or a new subtask plan when the controller has that capability; otherwise execution ends in failure and requests a hold. Quantitative real-robot success is reported only where an archived run directory provides the observation, action chunk, execution record, and post-execution verification.

\FloatBarrier
\subsubsection{Architectural Efficiency}
\label{sec:exp-eff}

\textbf{Results.} Table~\ref{tab:comparison} compares the three approaches. On its first run, Code as Policies costs roughly \$50 in tokens and takes about 2 hours. Reusing a skill reduces this to 10--20 minutes, though gesture formation still needs human guidance. Astra Direct Control costs roughly \$200 in tokens and takes about 60 minutes. \method initially costs \$25--30 in tokens and takes about 6 minutes for scene modeling and planning. With a calibrated scene already available, \method skips modeling and plans in about 3 minutes at a token cost of \$10--15.

\begin{table}[ht]
\centering
\small
\begin{tabularx}{\textwidth}{@{}p{0.15\textwidth}*{3}{>{\raggedright\arraybackslash}X}@{}}
\toprule
Dimension & Code as Policies & Astra Direct Control & Linker-DREAM \\
\midrule
Main strength & Geometrically consistent execution & Adaptability to visual feedback across tasks & Fast planning with reusable scene assets \\
Main weakness & Hand guidance needed; poor cross-object transfer & High token cost; no reusable skill & Depends on modeling + calibration \\
Experience reuse & Reuses task experience \& control programs & Mostly online observation & Reuses scene, robot geometry \& object assets \\
\bottomrule
\end{tabularx}
\caption{Comparison of real-robot control methods. The real-robot workflow permits cross-episode scene reuse. Our RoboDojo Agent Track evaluation does not.}
\label{tab:comparison}
\end{table}

\begin{figure}[!ht]
  \centering
  \includegraphics[width=\textwidth]{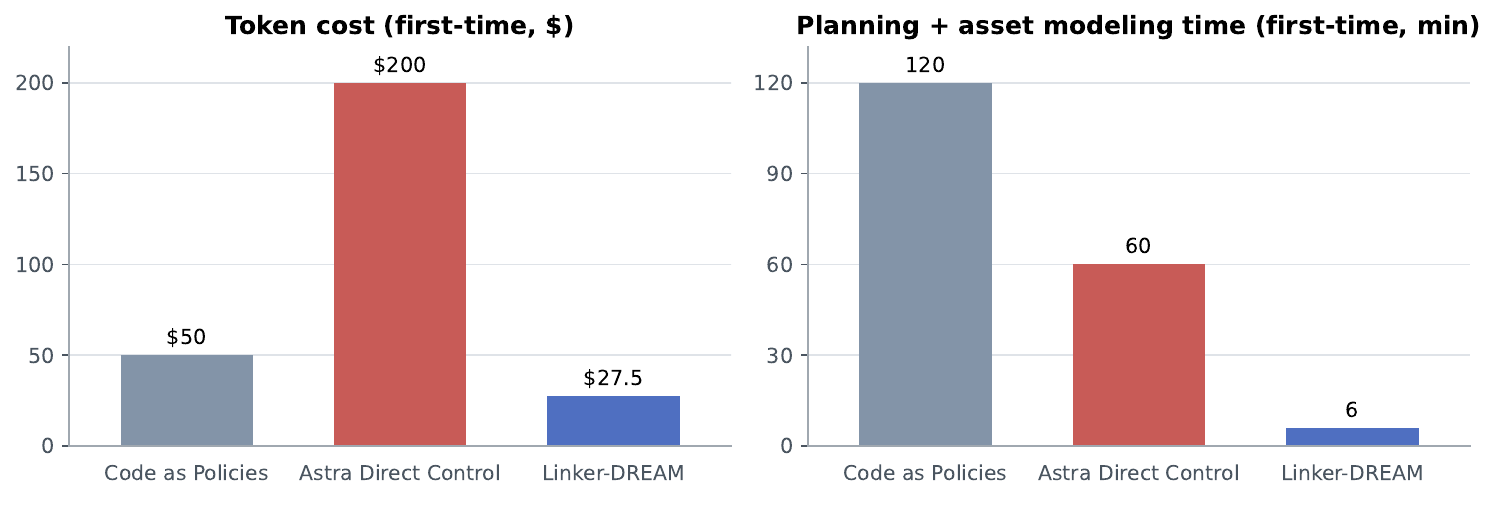}
  \caption{First-run token costs and planning times. For \method, the time includes initial scene modeling, and the cost bar shows the midpoint (\$27.50) of the estimated \$25--30 range. With scene reuse, \method costs \$10--15 and takes about 3\,min.}
  \label{fig:efficiency}
\end{figure}

\FloatBarrier
\textbf{Real-robot planning time and token cost.} Compared with the 60\,min required by Astra Direct Control, \method reduces planning time by about 90\% on the first run (6\,min including modeling) and 95\% with scene reuse (3\,min). Reusing the scene halves the planning time. The estimated token-cost reduction relative to Astra Direct Control is
\begin{equation}
\eta_{\mathrm{cost}} = 1 - \frac{C_{\mathrm{DREAM}}}{C_{\mathrm{Astra}}}
\in \begin{cases}
[85\%,\,87.5\%] & \text{first run},\\
[92.5\%,\,95\%] & \text{with scene reuse}.
\end{cases}
\label{eq:cost}
\end{equation}

\textbf{Measurement scope.} We timed Astra Direct Control and \method on the same task and real-robot workstation. Figure~\ref{fig:efficiency} plots first runs only. The costs $C_{\mathrm{Astra}}$ and $C_{\mathrm{DREAM}}$ denote the respective estimated token expenditures in US dollars. These measurements describe this task and setup, without averaging across seeds.

\section{Conclusion}

We introduced \method to separate two decisions in dexterous manipulation. Imagined contact references express how the hand or a held object should interact with a target. Geometry-grounded search then determines whether the robot can realize that interaction along a feasible path. A configurable harness adapts both stages to the robot's cameras, arms, and end effectors. System2 returns an action chunk and its contact representation without training a task-specific System1 policy.

On four selected RoboDojo tasks, \method achieves a mean process score of 90.5 over 40 episodes. In real-robot experiments with System0 disabled, \method achieved an overall task success rate of 80.0\% (56 of 70 trials). Isolating the contribution of visual strategy selection will require a controlled comparison with a single reference and with language-only planning. We will report the effects of integrating System0 separately.

\FloatBarrier

\section{LLM Usage Statement}

We use a planning/foundation model for task decomposition and SOP orchestration and an image-generation model for candidate task keyframes. A vision-language model ranks the visual candidates by task completion, then contact stability, then posture naturalness. Physical search checks feasibility. Blender is used for calibrated procedural scene reconstruction. All experimental observations and cost estimates were recorded and verified by the authors, who take full responsibility for this work.

\FloatBarrier

\begingroup
\renewcommand{\bibfont}{\small}
\setlength{\bibsep}{6pt plus 1pt minus 1pt}
\hypersetup{urlcolor=irisBlue}

\endgroup

\end{document}